\documentclass{applemlr}
\usepackage{amsmath}
\usepackage{amsfonts}
\usepackage{amssymb}
\usepackage{colortbl}
\usepackage{xspace}
\usepackage{booktabs}
\usepackage{tikz}
\usepackage{enumitem}
\usepackage{silence}
\usepackage{multirow}

\usetikzlibrary{positioning, calc}
\usetikzlibrary{decorations.pathmorphing}

\makeatletter
\patchcmd{\wrong@fontshape}{\@gobbletwo}{}{}{}
\makeatother
\numberwithin{equation}{section}
\makeatletter
\AtBeginDocument{
  \urlstyle{sf}
  
}
\makeatother

\usepackage{url}
\usepackage[utf8]{inputenc}
\usepackage{float}
\usepackage{pifont}
\usepackage{pgfplots,pgfplotstable}
\pgfplotsset{compat=1.18}
\definecolor{flintAstra}{HTML}{0049A8}
\definecolor{flintOpusFiveFive}{HTML}{95140A}
\definecolor{flintOpus}{HTML}{DA5B4A}
\definecolor{flintGemini}{HTML}{17A2A0}
\definecolor{flintKimi}{HTML}{F2C14E}
\definecolor{flintSonnet}{HTML}{B05CB8}
\definecolor{flintQwen}{HTML}{509E52}
\definecolor{flintArgon}{HTML}{005C5B}
\definecolor{flintNeon}{HTML}{17A2A0}
\definecolor{flintSonnetFiveFive}{HTML}{782580}
\definecolor{flintOpusFourEight}{HTML}{FFB0A3}
\definecolor{flintSol}{HTML}{A6C9FF}
\definecolor{flintKimiThreeOne}{HTML}{B77B00}
\definecolor{flintHuman}{HTML}{2B2B2B}

\definecolor{flintAxis}{HTML}{9A9A9A}

\tikzset{every picture/.append style={
  execute at begin picture={\sffamily}}}

\pgfdeclareplotmark{flint hexagon}{%
  \pgfpathmoveto{\pgfpointpolar{30}{\pgfplotmarksize}}%
  \pgfpathlineto{\pgfpointpolar{90}{\pgfplotmarksize}}%
  \pgfpathlineto{\pgfpointpolar{150}{\pgfplotmarksize}}%
  \pgfpathlineto{\pgfpointpolar{210}{\pgfplotmarksize}}%
  \pgfpathlineto{\pgfpointpolar{270}{\pgfplotmarksize}}%
  \pgfpathlineto{\pgfpointpolar{330}{\pgfplotmarksize}}%
  \pgfpathclose
  \pgfusepathqfillstroke
}

\pgfdeclareplotmark{flint star}{%
  \pgfpathmoveto{\pgfpointpolar{90}{\pgfplotmarksize}}%
  \pgfpathlineto{\pgfpointpolar{126}{0.45\pgfplotmarksize}}%
  \pgfpathlineto{\pgfpointpolar{162}{\pgfplotmarksize}}%
  \pgfpathlineto{\pgfpointpolar{198}{0.45\pgfplotmarksize}}%
  \pgfpathlineto{\pgfpointpolar{234}{\pgfplotmarksize}}%
  \pgfpathlineto{\pgfpointpolar{270}{0.45\pgfplotmarksize}}%
  \pgfpathlineto{\pgfpointpolar{306}{\pgfplotmarksize}}%
  \pgfpathlineto{\pgfpointpolar{342}{0.45\pgfplotmarksize}}%
  \pgfpathlineto{\pgfpointpolar{18}{\pgfplotmarksize}}%
  \pgfpathlineto{\pgfpointpolar{54}{0.45\pgfplotmarksize}}%
  \pgfpathclose
  \pgfusepathqfillstroke
}

\pgfplotsset{
  flint axis/.style={
    scale only axis,
    axis x line*=bottom, axis y line*=left,
    axis line style={-, flintAxis, line width=0.5pt},
    tick align=outside, major tick length=2pt,
    tick style={flintAxis, line width=0.5pt},
    ytick style={draw=none},
    xmajorgrids=false, ymajorgrids=false,
    tick label style={font=\scriptsize, text=black},
    /pgf/number format/assume math mode=true,
    xticklabel={\pgfmathprintnumber{\tick}}, yticklabel={\pgfmathprintnumber{\tick}},
    label style={font=\footnotesize, text=black},
    every axis plot/.append style={line join=round},
    clip=false,
  },
  flint astra/.style={flintAstra, line width=1.25pt, mark=flint star, mark size=2.8pt,
    mark options={solid, fill=flintAstra, draw=white, line width=0.4pt}},
  flint opus55/.style={flintOpusFiveFive, line width=0.9pt, mark=*, mark size=1.9pt,
    mark options={solid, fill=flintOpusFiveFive, draw=white, line width=0.4pt}},
  flint opus/.style={flintOpus, line width=0.9pt, mark=*, mark size=1.9pt,
    mark options={solid, fill=flintOpus, draw=white, line width=0.4pt}},
  flint gemini/.style={flintGemini, line width=0.9pt, mark=triangle*, mark size=2.5pt,
    mark options={solid, fill=flintGemini, draw=white, line width=0.4pt}},
  flint kimi/.style={flintKimi, line width=0.9pt, dashed, mark=pentagon*, mark size=2.1pt,
    mark options={solid, fill=flintKimi, draw=white, line width=0.4pt}},
  flint sonnet/.style={flintSonnet, line width=0.9pt, mark=diamond*, mark size=2.5pt,
    mark options={solid, fill=flintSonnet, draw=white, line width=0.4pt}},
  flint qwen/.style={flintQwen, line width=0.9pt, dashed, mark=flint hexagon, mark size=1.9pt,
    mark options={solid, fill=flintQwen, draw=white, line width=0.4pt}},
  flint argon/.style={flint gemini, flintArgon,
    mark options={solid, fill=flintArgon, draw=white, line width=0.4pt}},
  flint neon/.style={flint gemini, flintNeon,
    mark options={solid, fill=flintNeon, draw=white, line width=0.4pt}},
  flint sonnet55/.style={flint sonnet, flintSonnetFiveFive,
    mark options={solid, fill=flintSonnetFiveFive, draw=white, line width=0.4pt}},
  flint opus48/.style={flintOpusFourEight, line width=0.9pt, mark=*, mark size=1.9pt,
    mark options={solid, fill=flintOpusFourEight, draw=white, line width=0.4pt}},
  flint sol/.style={flint astra, flintSol,
    mark options={solid, fill=flintSol, draw=white, line width=0.4pt}},
  flint kimi31/.style={flint kimi, flintKimiThreeOne,
    mark options={solid, fill=flintKimiThreeOne, draw=white, line width=0.4pt}},
  flint human/.style={flintHuman, line width=0.9pt, dotted, mark=x, mark size=2.3pt,
    mark options={solid, fill=white, draw=flintHuman, line width=0.6pt}},
}
\tikzset{flint note/.style={font=\scriptsize, text=black, inner sep=1pt}}

\pgfplotsset{
  flint eval curves/.style={flint axis,
    ymin=0, ymax=100, ytick={0,20,...,100},
    yticklabel={\pgfmathprintnumber[fixed, precision=0]{\tick}\%},
    ylabel={Solve rate},
    legend cell align=left,
    legend style={draw=none, fill=none, font=\scriptsize, text=black, at={(1.04,0.5)}, anchor=west,
      /tikz/every row/.append style={row sep=1pt}},
    legend image post style={xscale=1}},
}

\setlist{leftmargin=1.5em, topsep=2pt, partopsep=0pt, itemsep=1pt, parsep=0pt}

\title{Benchmarking Embodied Fluid Intelligence}

\author[1,2,*]{Boyang Deng}
\author[1]{Carl Vondrick}
\author[1]{Raja Giryes}
\author[1]{Santhosh Kumar Ramakrishnan}
\author[1]{Kevin Chen}
\author[2]{Gordon Wetzstein}
\author[1]{Philipp Kr\"ahenb\"uhl}
\author[1]{Vladlen Koltun}
\affiliation[1]{Apple}
\affiliation[2]{Stanford University}
\affiliation[*]{Work performed during an internship at Apple}

\renewcommand{\paragraph}[1]{\vspace{.3em}\noindent\textbf{#1}}

\newcommand{\Fig}[1]{Fig.~\ref{fig:#1}}
\newcommand{\Tab}[1]{Tab.~\ref{tbl:#1}}
\newcommand{\Sec}[1]{Sec.~\ref{sec:#1}}
\newcommand{\Appendix}[1]{Appendix~\ref{app:#1}}

\makeatletter
\newsavebox{\sidecapbox}
\long\def\sidecap@makecaption#1#2{\raggedright\small{\sffamily\sftextbf{#1}} #2\par}
\newcommand{\sidecaption}[2]{%
  \sbox{\sidecapbox}{#2}%
  $\vcenter{\hbox{\usebox{\sidecapbox}}}$\hfill
  \begin{minipage}[c]{\dimexpr\linewidth-\wd\sidecapbox-1.5em\relax}
    \let\@makecaption\sidecap@makecaption
    #1
  \end{minipage}}
\makeatother

\makeatletter
\DeclareRobustCommand\onedot{\futurelet\@let@token\@onedot}
\def\@onedot{\ifx\@let@token.\else.\null\fi\xspace}
\def\eg{\emph{e.g}\onedot}
\makeatother

\newcommand{\xmark}{\ding{56}}

\newcommand{\benchname}{{Flint}\xspace}
\newcommand{\ntasks}{{283}\xspace}
\newcommand{\websiteaddress}{apple-aiml-research.github.io/ml-flint}
\newcommand{\websiteurl}{https://\websiteaddress/}

\newcommand{\opus}{Claude Opus 5\xspace}
\newcommand{\opusfivefive}{Claude Opus 5.5\xspace}
\newcommand{\gptastra}{GPT-6 Astra\xspace}
\newcommand{\gptsol}{GPT-5.6 Sol\xspace}
\newcommand{\kimi}{Kimi K3\xspace}
\newcommand{\kimithreeonepro}{Kimi K3.1 Pro\xspace}
\newcommand{\qwen}{Qwen 3.8 27B\xspace}
\newcommand{\geminiargon}{Gemini 4 Argon\xspace}
\newcommand{\geminineon}{Gemini 4 Neon\xspace}
\newcommand{\sonnetfivefive}{Claude Sonnet 5.5\xspace}
\newcommand{\opusfoureight}{Claude Opus 4.8\xspace}

\begin{document}

\setlength{\textfloatsep}{8pt plus 2pt minus 2pt}
\setlength{\floatsep}{6pt plus 2pt minus 2pt}

\abstract{
We study embodied fluid intelligence, the capacity to efficiently infer and exploit the actionable structure of an unfamiliar environment from first-person perspective in immersive three-dimensional environments.
We present \benchname, a benchmark of \ntasks physical puzzles staged in immersive environments.
The agent perceives each environment from first-person perspective, using vision, with no privileged information. The agent must infer the environment's objective from the layout and appearance of the environment itself -- and then achieve the objective by physically manipulating the environment's mechanisms.
Our experimental results indicate that embodied fluid intelligence in frontier models has undergone a dramatic transformation. The success rate of frontier models on \benchname went from 25.6\% for Claude Opus 4.8 (released in late May 2026) to 98.1\% for Gemini 4 Neon (released in November 2026)~-- a 39x reduction in failure rate in six months. In comparison, human testers solved 92.9\% of \benchname environments on average.
We perform extensive analyses that shed light
on this transformation and highlight opportunities for further advancing embodied fluid intelligence.
}

\appto\metadatalist{{\centering\Large\sffamily\bfseries\href{\websiteurl}{\websiteaddress}\par}}

\maketitle

\begin{figure}[t]
\centering
\includegraphics[width=\linewidth]{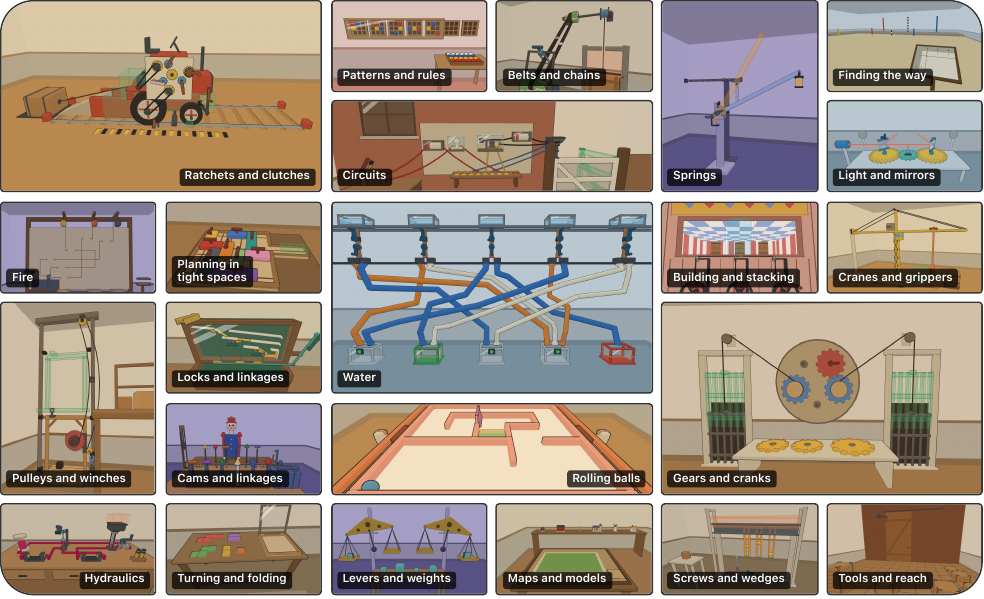}
\caption{
We introduce \benchname, a benchmark for \textbf{embodied fluid intelligence}.
Flint comprises 283 immersive three-dimensional environments based on a variety of physical mechanisms.
This figure shows a number of representative environments.
In each episode, an agent is embodied in a previously unseen environment, perceiving and acting in it via first-person egocentric perspective with no privileged information. The agent must infer the objective from the content of the environment itself, and must accomplish the objective by physically manipulating the environment.
}
\label{fig:teaser}
\end{figure}

\section{Introduction}
\label{sec:intro}

A hallmark of intelligence is the ability to solve problems for which prior experience provides no ready-made solutions.
Psychologists distinguish fluid intelligence~-- the capacity to reason through novel problems~-- from crystallized intelligence accumulated through experience~\citep{cattell1963theory}.
In artificial intelligence, \citet{chollet2019measure} argues that task performance can be acquired through priors and training, whereas ``true'' intelligence is revealed by skill-acquisition efficiency.
Humans and other animals display this ability.
Goffin's cockatoo, for example, can work out how an unfamiliar man-made puzzle functions through exploration \citep{auersperg2013explorative}.

In this work, we study embodied fluid intelligence, the capacity to efficiently infer and exploit unfamiliar physical mechanisms through first-person interaction in 3D environments.
We present \benchname, a benchmark for embodied \textbf{fl}uid \textbf{int}elligence.
In each \benchname episode,
the agent is embodied in a novel immersive three-dimensional environment that is populated by physical mechanisms that are arranged so as to indicate an implied desired transformation to the environment. The agent needs to infer the affordances (what can be acted upon), the environment's causal structure (the effects of various actions), and the objective itself. It must do so by exploring and physically engaging the environment, all via egocentric first-person perspective with no privileged information such as a map, localization, semantic classes, or direct access to the state of the world.

The methodology for \benchname stems from the following desiderata.
(a) Novelty, meaning the task-specific actionable structure should not be easily predictable without interactive exploration.
(b) Breadth, meaning the tasks must span many distinct mechanisms.
Sampling many layouts from one mechanism increases statistical coverage, but not the overall scope.
This calls for diversity in task mechanisms, rather than task instances.
(c) Resistance to shortcuts, meaning that tasks should not be easily solvable without understanding their principle of operation.

\begin{figure}[t]
    \centering
    \includegraphics[width=\linewidth]{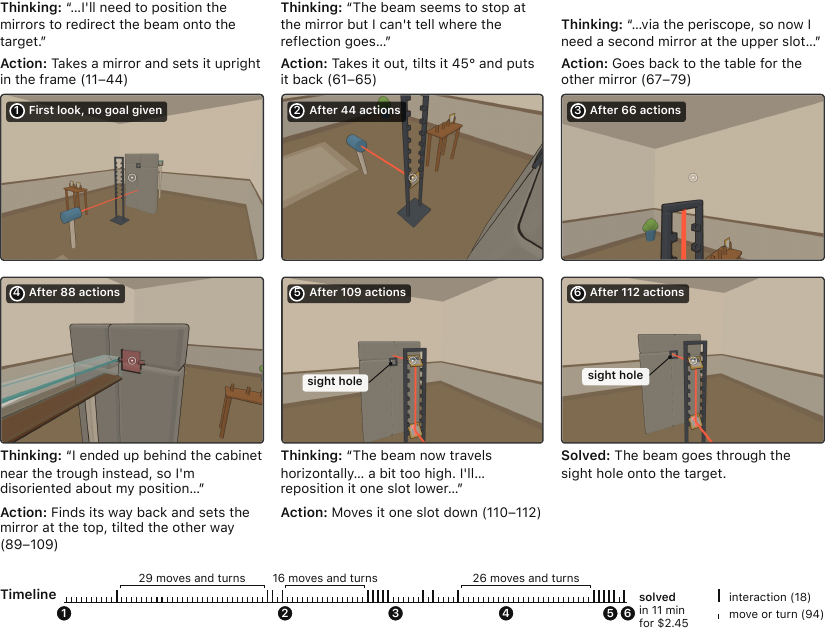}
    \vspace{-1em}
    \caption{An agent (\opusfivefive) solving an optical beam routing task in \benchname, without being told its goal.}
    \label{fig:play_episode}
\end{figure}

\benchname comprises \ntasks environments, which we categorize in terms of 23 families of mechanisms. \Fig{teaser} shows one environment from each family.
Each environment contains a physical puzzle.
An agent moves, observes, and acts to achieve the environment's objective, which must be inferred from the environment itself.
\Fig{play_episode} shows an agent working its way through one of the \ntasks environments.
We use coding agents for scalable task creation, similar to recent work on agent-driven task generation~\citep{xia2026sage, faldor2025omni}.
Our coding agents
build environments by composing a library of human-verified mechanisms like lights, mirrors, circuits, springs, and gears
inside a physics-enabled 3D engine.
Different environments have different action--effect mechanisms and goals, providing novelty and breadth across problems.
We perform adversarial testing of environments using other agents
to identify and eliminate shortcuts that bypass the intended mechanisms, followed by human validation.

Our experiments demonstrate that embodied fluid intelligence in frontier models has undergone a dramatic transformation in six months. \opusfoureight, which was released in late May 2026, reaches a $25.6\%$ success rate on \benchname with a per-environment budget of $\$500$.
\gptsol and \opus, released in early and late July 2026, reach $40.2\%$ and $53.1\%$, respectively. \opusfivefive, \gptastra\footnote{\gptastra and \gptsol were only accessed by Stanford authors and were not accessed by Apple authors.}, and \geminiargon, released over September and October 2026, solve $85.7\%$, $92.5\%$, and $96\%$ of \benchname environments, respectively. \geminineon, released in November 2026, solves $98.1\%$. In comparison, human testers solved $92.9\%$ of \benchname environments on average. Thus, the ``failure rate'' (being confronted with an unfamiliar physical environment and not being able to achieve its implied objective) has dropped from 74.4\% to 1.9\%~-- \textbf{a 39x reduction in six months}.

To understand what changed across model generations, we separate gathering experience from interpreting it.
We find that the latest frontier models have mainly improved at interpreting what they observe.
We have also compared the models' strategies with the approaches taken by human testers.
On matched successful runs, frontier agents visit fewer states than humans but incur much higher costs per state.

\section{Related Work}
\label{sec:related}

\textbf{Fluid intelligence evaluation.}
Psychometric theories distinguish the ability to reason through unfamiliar problems from knowledge and skills retrieved from prior experience \citep{cattell1963theory,horn1966refinement}.
Transposed to AI evaluation, this distinction raises a basic attribution problem, where a benchmark score reflects both what an agent brings to the task and what it can learn from the evidence at hand.
To address this problem,
PGM \citep{barrett2018measuring} and RAVEN \citep{zhang2019raven} test systematic reasoning over abstract visual structures, while ARC \citep{chollet2019measure} requires induction of a task rule from a small set of demonstrations.
More recently, GENIUS \citep{an2026genius} tests multimodal models on inducing novel patterns, following ad-hoc constraints, and adapting to contextual rules in visual generation.
These benchmarks reduce reliance on familiar semantics, but often provide the evidence needed for inference directly to the agent.
More interactive settings couple reasoning with the choice of what evidence to gather.
Comparative-cognition experiments have shown that animals can uncover the operation of unfamiliar apparatuses through active manipulation attempts \citep{auersperg2013explorative}.
In AI evaluation,
Animal-AI \citep{crosby2020animalai,voudouris2025animal} evaluates transfer to novel configurations composed from a simulator and interaction repertoire available during training.
ARC-AGI-3 \citep{foundation2026arc} evaluates the acquisition of an unfamiliar environment's goal and mechanism at test time through interactions.
We extend this line of work to embodied fluid intelligence, where agents must efficiently infer and exploit the physical mechanisms in unfamiliar immersive environments to accomplish goals.

\textbf{Spatial intelligence benchmarks.}
Spatial intelligence benchmarks commonly evaluate scene understanding, memory, and functional reasoning from recorded observations \citep{yang2025thinking,zhang2026sfi}.
Embodied AI benchmarks \citep{kolve2017ai2thor,savva2019habitat,shridhar2020alfred,li2023behavior,yang2025embodiedbench} add active navigation, manipulation, and planning in 3D environments.
Benchmarks structured around household environments, however, are largely organized around familiar places, objects, and activities, and thus lean heavily on crystallized intelligence.
MineDojo~\citep{fan2022minedojo} provides substantial variation in goals and world configurations, but every episode remains governed by an established game mechanism;
abundant public demonstrations and documentation further skew this setting towards crystallized intelligence.
Megaverse~\citep{petrenko2021megaverse} provides a high-throughput platform for training embodied agents in immersive environments.
PHYRE~\citep{bakhtin2019phyre} and I-PHYRE~\citep{li2024iphyre} test intuitive physical reasoning.
VisEscape \citep{lim2025visescape}, MM-Escape \citep{wang2025mmescape}, and ESI-Bench \citep{hong2026esibench} require interactive exploration for unconventional tasks in familiar household environments.
\benchname focuses on interactive challenges in novel environments with unfamiliar mechanisms, enabling the study of embodied fluid intelligence.

\textbf{Spatial task generation.}
Many spatial intelligence benchmarks \citep{kolve2017ai2thor, savva2019habitat, li2023behavior, hong2026esibench} rely on manually authored tasks.
Procedural generation~\citep{cobbe2020procgen,deitke2022procthor} has expanded level and scene distributions.
More recently, code-generating agents have been used to accelerate and scale the production of tasks and environments, as well as policy evaluation~\citep{wang2024gensim,wang2024robogen,faldor2025omni,xia2026sage,chen2026manipeval}.
We use coding agents to build environments, most with several variants, and to harden each environment against unintended solutions.

\section{\benchname: A Benchmark for Embodied Fluid Intelligence}
\label{sec:gensys}

We use coding agents to design, build, and verify each task.
The process begins by creating the interactive engine, including the environment and robot, the controls, and a library of 50 kinds of parts, all playtested by humans.
An orchestrating agent writes a brief for nearly every environment, a builder agent builds the environment with its variants, and other agents attack and harden it.
We describe the tasks, then the workflow for building, curating, and validating them.

\label{sec:gensys-worlds}
\textbf{Embodied tasks with unfamiliar mechanisms.}
Each task is an independently playable puzzle in an immersive three-dimensional environment.
The environment contains parts such as pulleys, gears, springs, and mirrors, coupled through a task-specific composition, with a goal that is usually not stated and must be inferred from the environment itself.
Some goals are marked, such as an outline where a crate should rest, while others are not, such as a balance beam that hangs out of level with nothing to say that it should be made level.
Each environment is driven by a mechanism, defined as the set of rules about what can be interacted with, what effects each interaction has, and how the action-effect coupling relates to the goal.
An agent receives egocentric visual observations and acts through a direct interface for navigation, camera control, and object interaction.
The interface does not expose any privileged information, such as a map, the agent's precise location, third-person perspective, hidden world state, or semantic labels.
To solve a task, the agent must act within the environment, observe the consequences of its actions, infer the environment's objective and the operating principles of its mechanisms, and accomplish the objective via appropriate action sequences.

A central design aim is unfamiliarity. An environment's mechanism should be hard to predict without interacting with it.
We design for this by combining familiar parts such as levers and pulleys in unfamiliar ways.
The environments undergo simulated physical and causal processes based on the agent's actions. Agents receive no explicit intermediate progress signal and must infer progress by observing the consequences of their actions within the environment.
Most environments also have several variants that share the same operating principle but require different solutions.
Recognizing the puzzle alone is therefore insufficient.
The agent must determine the solution-relevant properties of the variant it encounters.

\label{sec:gensys-authoring}
\textbf{Agentic creation.}
We use a multi-agent workflow to build environments from a shared library of verified interactive parts and simulation capabilities.
We first use a dedicated coding agent to develop the engine that implements the rendering, simulation, and interaction framework.
In this step, the coding agent also develops a library of interactive parts, such as springs, belts, pipes, and mirrors.
Both the engine and the asset library are implemented in ThreeJS \citep{threejs} with physics support from Rapier \citep{rapier}. A human playtester participates in this step to verify the engine and assets.
Once the engine and parts are in place, we build the environments in rounds. Later rounds add new parts as needed.
We have a dedicated orchestrating coding agent to author environment briefs, which specify the goal, the crux of the puzzle, and how the environment's variants differ.
For inspiration, we give the agent the U.S. Navy manuals \emph{Basic Machines and How They Work} and \emph{Basic Electricity}~\citep{navy1971machines,navy1970electricity}.
We also refer the agent to mental rotation~\citep{shepard1971mental} and games such as Rush Hour and Sokoban~\citep{ramakrishnan2026sheep}.
A flock of subagents then receives the design briefs and develops in parallel.
They compose the required parts into the environment, build its variants, and record the solution for each variant.

\label{sec:benchmark}

\label{sec:curation}
\textbf{Automated curation.}
Once an environment is built, before admission to the benchmark, it needs to pass an extensive set of automated verification tests prepared during the engine and part development stage.
For each environment, the coding agent first iterates on its own to pass all verification tests.
These tests check that the environment does not solve itself, that its recorded solution solves it through the player's actions, and that the solution of one variant does not solve another.
Other tests screen for trivial solutions. Variants that are solved by 5 or more of 1000 random action sequences are sent back.
See \Appendix{unit-tests} for more details.
A second coding agent then attacks each environment, looking for ways to solve it without its intended insight, such as with an open-loop plan, or one variant's answer that also solves another.
When a breach is identified, a third agent hardens the environment.

\textbf{Human curation and human reference performance.}
Environments that pass the automated curation are further examined by human testers.
Each environment is first tested by a member of our team. Then two paid testers play every environment once. The two playtesters are assigned different variants of an environment where possible.
Playtesting led us to retire 19 of the 305 environments that passed the automated curation. Most of them were environments that a playtester gave up on. We retired 3 others that needed precise timing or did not make sense as built.
The 283 verified environments form \benchname.
On these, the success rate of the paid playtesters is $92.9\%$.

\textbf{Validation.}
For the final 283 environments in \benchname, we further examine their validity for our intended evaluation of embodied fluid intelligence.
Our validation focuses on two questions:
1) \emph{Can the task be solved using the available actions and observations?}
    Recorded solutions verify that all 283 tasks can be completed through the available interface, while human playtesting assesses whether their goals and interactions can be discovered through play.
2) \emph{Are the interactive mechanisms unfamiliar?}
    To test this, we quiz agents about the environments before, during, and after their experience.
    For example, \opusfivefive answers $27\%$ of mechanism questions correctly before seeing the environment (chance is $26\%$), $44\%$ from the opening view, and $73\%$ after play.
    Further details and results are provided in \Appendix{unit-tests}.

\label{sec:protocol}

\textbf{Evaluation protocol.}
We evaluate agents through interactive episodes in the \benchname environments.
For each episode, the agent starts from a fresh environment and model context.
It is given a prompt that describes the available actions, together with its first view of the environment.
The prompt usually does not state the goal, so the agent must infer the objective from the environment itself.
Some environments have outlines, painted zones, or visual targets, while others require the agent to infer possible goals and act towards them.
(Three environments whose goal can only be put into words, such as which way an ordering runs, state it in the prompt.)
The agent uses the same controls as a human player.
It can walk, turn its view, click, drag a part, and turn or tilt a piece it is carrying.
It can also undo its last action, reset the environment, or wait while the environment settles.
Clicking is the action that signifies an interaction attempt~-- if the agent clicks on an interactable object, a corresponding interaction takes place.
After each action, the agent receives the frames rendered while the environment moves and a final frame once it comes to rest, together with the number of actions used so far.
When an action fails and a person's screen would say why, the agent receives the same caption, \eg ``Nothing to click there''; otherwise, it is not told whether the action had any effect (\Appendix{harness}).
The agent plays in a loop of \emph{model calls}: each call sends the model the environment's response to its latest actions, and the model submits one or more new actions.
As for a human player, the number of actions is not limited.
An episode ends when the environment is solved, after its model calls add up to 8 hours, or once its cost reaches \$500.
If the agent responds to a call without acting, it is told that the environment is not solved, and a second such response in a row ends the episode.

\textbf{Task distribution.}
The 283 environments in \benchname span a wide range of mechanisms.
These mechanisms encompass rigid-body dynamics, rigid-body contact, articulated kinematics, linkage kinematics, simplified geometric optics, water and hydraulics, simple electrical circuits, and fire.
The environments are built from a library of 50 kinds of parts, from gears, springs, and ropes to pipes, wires, and fuses.
On average, each environment has 8 moving parts, about 3 of which are loose pieces that the agent can carry.
In terms of episode length, the recorded optimal solutions take up to 77 actions per environment, with a median of 8, not counting walking and turning.
The environments are grouped into 23 families based on their principal mechanisms or task types, such as pulleys and winches, springs, water, and finding the way.
All environments are shown in \Appendix{rooms}.
Most environments also call for an ability beyond understanding their mechanism, such as quantitative reasoning, composition, spatial cognition, or planning.

\section{Benchmarking Embodied Fluid Intelligence}
\label{sec:analysis}

\textbf{Setup.}
We evaluate 11 multimodal LLM agents, including both proprietary and open-weight models.
The proprietary models are \geminineon, \geminiargon, \gptastra, \gptsol, \opusfivefive, \opus, \opusfoureight, and \sonnetfivefive; the open-weight models are \kimithreeonepro, \kimi, and \qwen.
Our selection covers different generations of the same model, \eg \opus and \opusfivefive, and different models from the same provider, \eg \opusfivefive and \sonnetfivefive.
We follow prior agent benchmarks~\citep{zhou2024webarena} in evaluating each agent with one rollout per environment variant under the same interaction interface, with a fresh context for every episode.
We report performance across cost limits up to \$500 per task and recommend a \$20 limit for routine evaluation.

\textbf{Metrics.}
We report solve rate as a function of the cost limit and success-weighted cost efficiency (SCE) relative to human play.
For episode $i$, SCE is defined as
$\mathrm{SCE}_i=\mathbf{1}[\mathrm{success}_i]\,
c_i^{\mathrm{ref}}/\max(c_i^{\mathrm{ref}},c_i)$,
where $c_i$ is the agent's inference cost in USD, $c_i^{\mathrm{ref}}$ is the reference human labour cost for the same environment variant, and $\mathrm{success}_i$ indicates success within the selected cost limit.
SCE has the form of success weighted by path length~\citep[SPL;][]{anderson2018evaluation}, with cost in place of path length.
We convert human play time to cost at \$25 per hour.\footnote{We round the U.S.\ median hourly wage to \$25~\citep{bls2026oews}.}
For both metrics, we average over evaluated variants within each environment, then over environments, giving each environment equal weight.
Solve rate includes all environment variants; SCE includes environment variants with a successful human reference.

\begin{figure}[p]
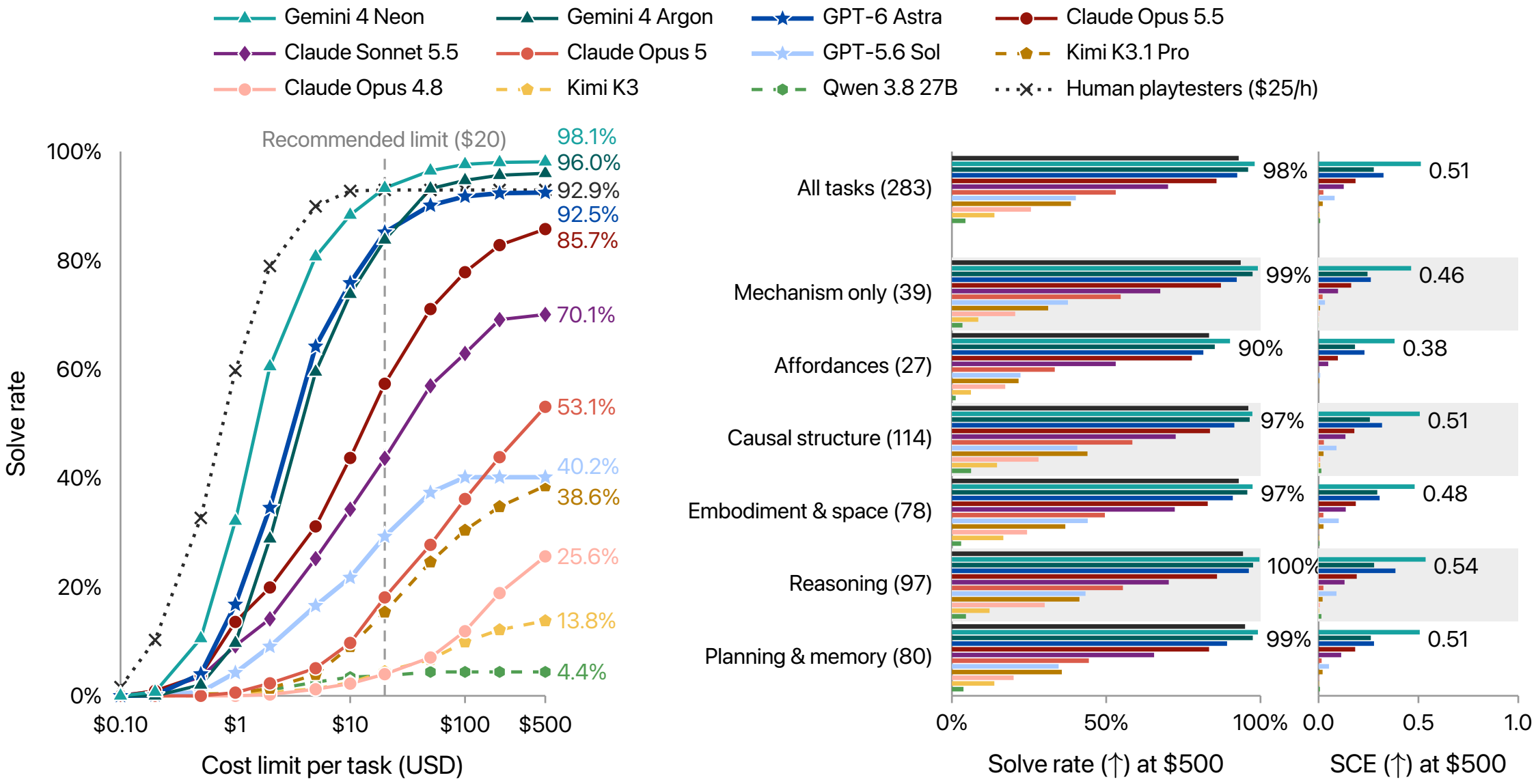

  \begin{minipage}[t][\textheight][s]{\linewidth}
    \centering
    \vspace*{\fill}
    \centering
\input{figs/data/eval_models}
\pgfplotstableread[col sep=comma]{figs/data/eval_facets_solve.csv}\flintFacetSolve
\pgfplotstableread[col sep=comma]{figs/data/eval_facets_sie.csv}\flintFacetSIE
\pgfplotstablegetelem{0}{n}\of\flintFacetSIE
\edef\flintHumanReferenceRooms{\pgfplotsretval}
\pgfplotstableread{figs/data/eval_cost_curve.dat}\flintCostSpent
\pgfplotsset{
  flint eval bars/.style={flint axis, height=150pt,
    y dir=reverse, ymin=-0.6, ymax=8.0, ytick={0,1.65,2.8,3.95,5.1,6.25,7.4},
    ymajorgrids=false, ytick style={draw=none}, xmajorgrids=false, xmin=0,
    xbar, bar width=0.072, bar shift=0pt},
  flint bar value/.style={nodes near coords={#1}, nodes near coords align={horizontal},
    every node near coord/.append style={font=\scriptsize, text=black,
      anchor=west, inner sep=0pt, xshift=2pt}},
}
\newcommand{\flintFacetBands}[1]{%
  \fill[black!7] (axis cs:0,1.075) rectangle (axis cs:#1,2.225);
  \fill[black!7] (axis cs:0,3.375) rectangle (axis cs:#1,4.525);
  \fill[black!7] (axis cs:0,5.675) rectangle (axis cs:#1,6.825);
}
\flintEvalLegendRow\par\vspace{3pt}
\begin{tikzpicture}
\begin{axis}[flint eval curves, name=cost, clip=false, width=117pt, height=150pt,
  xmode=log, log basis x=10, xmin=0.1, xmax=500, xtick={0.1,1,10,100,500},
  xticklabels={\$0.10,\$1,\$10,\$100,\$500},
  xlabel={Cost limit per task (USD)}, xlabel style={align=center},
]
  \draw[flintAxis, densely dashed, line width=0.6pt]
    (axis cs:20,0) -- (axis cs:20,100);
  \node[font=\scriptsize, text=gray, anchor=south, inner sep=2pt, yshift=-2pt]
    at (axis cs:20,100) {Recommended limit (\$20)};
  \flintEvalPeoplePlots{\flintCostSpent}{limit}
  \flintEvalPlots{\flintCostSpent}{limit}
  \pgfplotstablegetrowsof{\flintCostSpent}
  \pgfmathtruncatemacro{\flintLastRow}{\pgfplotsretval-1}
  \def\flintEndRate#1#2#3{%
    \pgfplotstablegetelem{\flintLastRow}{#1}\of\flintCostSpent
    \edef\flintRate{\pgfplotsretval}
    \edef\flintPlaceRate{\noexpand\node[anchor=west, font=\noexpand\scriptsize, text=#2, inner sep=0pt,
      xshift=3pt, yshift=#3pt] at (axis cs:500,\flintRate)
      {\noexpand\pgfmathprintnumber[fixed,fixed zerofill,precision=1]{\flintRate}\noexpand\%};}\flintPlaceRate}
  \flintEndRate{neon}{flintNeon}{7}
  \flintEndRate{argon}{flintArgon}{3}
  \flintEndRate{human}{flintHuman}{0}
  \flintEndRate{astra}{flintAstra}{-6}
  \flintEndRate{opus55}{flintOpusFiveFive}{-3}
  \flintEndRate{sonnet55}{flintSonnetFiveFive}{0}
  \flintEndRate{opus}{flintOpus}{0}
  \flintEndRate{sol}{flintSol}{3}
  \flintEndRate{kimi31}{flintKimiThreeOne}{-3}
  \flintEndRate{opus48}{flintOpusFourEight}{0}
  \flintEndRate{kimi}{flintKimi}{0}
  \flintEndRate{qwen}{flintQwen}{0}
\end{axis}
\begin{axis}[flint eval bars, name=solve, at={(cost.north east)}, anchor=north west, xshift=112pt, width=85pt,
  yticklabels from table={\flintFacetSolve}{label},
  xmax=100, xtick={0,50,100}, xticklabel={\pgfmathprintnumber{\tick}\%},
  xlabel={Solve rate ($\uparrow$) at \$500},
]
  \flintFacetBands{100}
  \flintEvalBars{\flintFacetSolve}{\pgfmathprintnumber[fixed, precision=0]{\pgfplotspointmeta}\%}
\end{axis}
\begin{axis}[flint eval bars, name=sie, at={(solve.north east)}, anchor=north west, xshift=16pt, width=55pt,
  yticklabels={},
  xmax=1, xtick={0,0.5,1},
  xticklabel style={/pgf/number format/.cd, fixed, fixed zerofill, precision=1},
  xlabel={SCE ($\uparrow$) at \$500}, xlabel style={align=center},
]
  \flintFacetBands{1}
  \flintEvalModelBars{\flintFacetSIE}{\pgfmathprintnumber[fixed, fixed zerofill, precision=2]{\pgfplotspointmeta}}
\end{axis}
\end{tikzpicture}
\par
\setlength{\abovecaptionskip}{0pt}
\vspace{-1pt}
\caption{
\textbf{Quantitative evaluation on Flint.}
\emph{Left:} solve rate versus cost limit per task, with exact solve rates at \$500 labelled.
\emph{Right:} The bars show results at \$500 for all tasks and for each ability group (task counts in parentheses).
We group abilities tested by various environments into affordances, causal structure, embodiment and space, reasoning, and planning and memory, alongside rooms requiring mechanism understanding alone. A room may belong to multiple ability groups.
In each group, the number marks the highest solve rate or success-weighted cost efficiency (SCE) within the group.
SCE uses a successful human play of the exact room version as its reference, with failures and runs costing more than \$500 scored zero.
We recommend a \$20 limit, whose solve rates strongly correlate with those at \$500 (Pearson's $r=0.95$).
}
\label{fig:quant}
    \par\vspace{\fill}
    \input{figs/release}
    \par\vspace*{\fill}
  \end{minipage}
\end{figure}

\textbf{Results.}
Figures~\ref{fig:quant} and~\ref{fig:release} show that the strongest agents approach or exceed the human solve rate, but are at present less cost-efficient.
At the \$500 per-environment cap, \geminineon achieves a $98.1\%$ solve rate, followed by \geminiargon at $96.0\%$, \gptastra at $92.5\%$, and \opusfivefive at $85.7\%$, compared with $92.9\%$ for human playtesters.
The strongest evaluated open-weight model, \kimithreeonepro, reaches $38.6\%$.
Despite their high (and in some cases superhuman) solve rates, the leading agents do not yet match humans in cost efficiency: \geminineon achieves the highest overall SCE of $0.51$, followed by \gptastra at $0.33$, \geminiargon at $0.28$, and \opusfivefive at $0.19$.
Since evaluating at \$500 per environment is costly, we recommend a \$20 cost limit for routine evaluation and model comparison: solve rates at this limit strongly correlate with those at \$500 across the evaluated models (Pearson's $r=0.95$).
\Fig{release} shows solve rate and SCE by release date at both budgets.
At \$20, solve rate rises from $29.3\%$ for \gptsol to $85.2\%$ for \gptastra and from $18.1\%$ for \opus to $57.3\%$ for \opusfivefive.
\geminineon solves $93.3\%$ of the environments at \$20, slightly above the human solve rate of $92.9\%$ and down from $98.1\%$ at \$500. It has the highest SCE at both budgets ($0.51$).
We thus find a dramatic leap in embodied fluid intelligence over the course of six months.

\begin{figure}[!t]
    \centering
    \includegraphics[width=\linewidth]{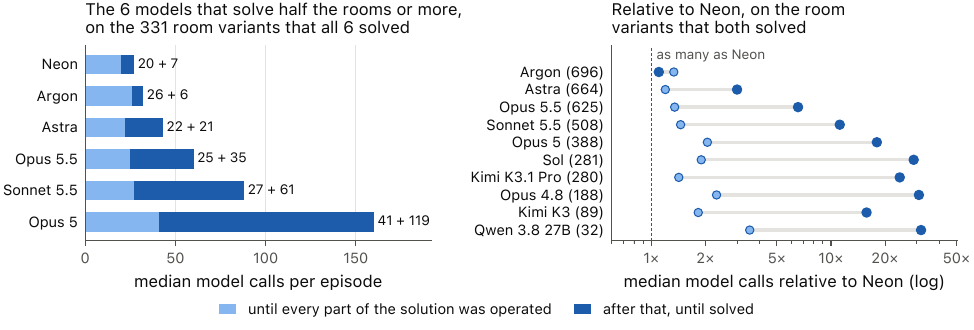}
    \vspace{-2em}
    \caption{\textbf{Finding the solution's parts vs.\ using them.}
    The agent plays in a loop of model calls: each call sends the model the frames from its latest actions, and the model responds with one or more new actions.
    We split each episode at the moment the agent has operated every part that the room variant's recorded solution uses, such as a lever, a crate, or a mirror, and count the model calls before and after it.
    \emph{Left:} the six models that solve at least half of the rooms, on the 331 room variants that all six solved.
    The light part of each bar shows the median number of model calls until the split, and the dark part the median after it, until the room is solved.
    \emph{Right:} every other model against \geminineon, on the room variants that both solved after operating every part (number in brackets).}
    \label{fig:discovery}
\end{figure}

\textbf{Finding the parts or using them?}
Solving an environment takes two steps: identifying the parts that matter, and working out how to use them.
To see which step the latest models improved, we split each episode at the moment the agent has operated every part that the variant's recorded solution uses, such as a lever, a crate, or a mirror, and count how many model calls the agent needs before and after this moment.
We count model calls rather than actions because models differ in how many actions they send in one call and in how finely they split a movement (\Appendix{interaction}).
\Fig{discovery} shows that the models differ little in finding the parts, and greatly in using them.
On the 331 environment variants solved by all six models that solve at least half of the environments, each model operates every part within a median of 20--41 model calls, but then needs from 6 (\geminiargon) to 119 (\opus) more to finish.
Compared with \geminineon on the variants that both solved, every other model needs $1.2$--$2.3\times$ as many model calls to operate every part ($3.5\times$ for \qwen), and all except \geminiargon ($1.1\times$) need $3$--$32\times$ as many to finish.
Using the parts is where the latest models improved most: on the variants that each solved along with \geminineon, after operating every part, \opusfoureight needs a median of 232 model calls to finish, \opus needs 144, and \opusfivefive needs 59.
Across the eleven models, the fewer model calls an agent needs after operating every part in its own solved episodes, the higher its solve rate (Spearman's $\rho=-0.85$); the same holds for the number of model calls per new environment state ($\rho=-0.92$; \Appendix{interaction}).
Failures tell the same story: in $56$--$93\%$ of each model's failed episodes, the agent had already operated every part (\Fig{failed_after} in \Appendix{interaction}).
The primary challenge is therefore not finding the right objects, but working out how to use them.
Consistent with this, telling the agent how the environment works helps most where this understanding is weakest: at a \$20 per-environment cap, the environment's mechanism notes raise \gptsol's solve rate from $30\%$ to $50\%$, and \gptastra's from $86\%$ to $93\%$ (\Appendix{reruns}).

\begin{table}[t]
    \vspace{1em}
    \centering
    \setlength{\tabcolsep}{4pt}
    \resizebox{.96\linewidth}{!}{%
    \begin{tabular}{lcccccccc}
        \toprule
        \multirow{2}{*}{\textbf{Model}} & \multicolumn{4}{c}{\textbf{Unique states visited (re. Humans')}} & \multicolumn{4}{c}{\textbf{Cost per unique state (re. Humans')}} \\
        \cmidrule(lr){2-5}\cmidrule(lr){6-9}
        & All & High SCE & Low SCE & H$\rightarrow$L Increase & All & High SCE & Low SCE & H$\rightarrow$L Increase \\
        \midrule
        Gemini 4 Neon & 0.25 & 0.08 & 0.79 & $9.48\times$ & 10.22 & 7.06 & 17.13 & $2.43\times$ \\
        Gemini 4 Argon & 0.30 & 0.11 & 0.87 & $7.91\times$ & 20.49 & 11.66 & 36.89 & $3.16\times$ \\
        GPT-6 Astra & 0.36 & 0.12 & 1.14 & $9.22\times$ & 12.93 & 7.86 & 21.76 & $2.77\times$ \\
        Claude Opus 5.5 & 0.54 & 0.18 & 2.01 & $11.33\times$ & 24.57 & 7.95 & 62.97 & $7.92\times$ \\
        \bottomrule
    \end{tabular}}
    \small
    \setlength{\abovecaptionskip}{4pt}
    \caption{
    \textbf{Cost efficiency.}
    Cost per run is unique states visited $\times$ cost per state, both relative to humans.
    ``All'' covers matched successful runs at \$500: agents visit \emph{fewer} states but spend \emph{more} per state.
    ``High SCE'' and ``Low SCE'' denote each model's highest and lowest SCE quartiles.
    }
    \label{tbl:sce_state_efficiency}
\end{table}

\noindent \textbf{What remains at the frontier?}
Despite their high solve rates, frontier agents are at present less cost-efficient than humans, as shown by the cost curves and SCE bars in \Fig{quant}.
To understand this gap, \Tab{sce_state_efficiency} breaks cost down into the number of unique states visited and the cost per state, relative to humans on matched successful runs.
On these runs, \geminineon, \geminiargon, \gptastra, and \opusfivefive visit only $0.25\times$, $0.30\times$, $0.36\times$, and $0.54\times$ as many states as humans, respectively, yet spend $10.2\times$, $20.5\times$, $12.9\times$, and $24.6\times$ as much per state.
Improving the cost efficiency for each visited state is thus key to matching and surpassing human efficiency.
Comparing the highest- and lowest-SCE quartiles within each model, the human-relative number of states visited increases by a factor of $7.9$--$11.3$, and the human-relative cost per state by a factor of $2.4$--$7.9$.

\section{Conclusion}
\label{sec:conclusion}
A cockatoo facing an unfamiliar puzzle box does not need a manual.
It pokes, watches, and tries again until the box gives way.
\benchname asks the same of AI agents, placing them in immersive three-dimensional environments whose mechanisms and objectives must be inferred by acting in the environment and observing the consequences of these actions. The agents experience the environments solely through egocentric first-person perception, with no privileged information such as a map or direct access to the state of the world.
We observe a dramatic leap in embodied fluid intelligence. The failure rate of frontier models dropped by 39x in six months, and the best models now match or exceed human performance in inferring and accomplishing the objective implicit in each environment, while not yet matching humans in how efficiently they do so.
On matched successful runs, frontier agents generally visit fewer states, yet spend more per state.
One near-term challenge for embodied fluid intelligence is therefore to make each step less costly; and for the hardest tasks, to choose the steps more judiciously.

\clearpage

\bibliography{references}
\bibliographystyle{iclr2027_conference}

\clearpage
\beginappendix
\setlength{\textfloatsep}{12pt plus 2pt minus 2pt}
\setlength{\floatsep}{10pt plus 2pt minus 2pt}
\setlength{\intextsep}{10pt plus 2pt minus 2pt}
\raggedbottom
\widowpenalty=10000
\clubpenalty=10000
\makeatletter
\setlength{\@fptop}{0pt}
\setlength{\@fpsep}{12pt plus 1fil}
\setlength{\@fpbot}{0pt plus 1fil}
\makeatother
\renewcommand{\topfraction}{0.85}
\renewcommand{\textfraction}{0.1}
\renewcommand{\floatpagefraction}{0.75}

\section{Task Curation and Validation}
\label{app:unit-tests}

\subsection{Curation}

We verify each environment and its variants through automated checks, attacks by coding agents, and human playtesting.

\textbf{Automated checks.}
For each variant, we check that the environment does not solve itself and that the builder's recorded solution reaches the goal through the player actions used in evaluation.
For environments with multiple variants, we also check that a recorded solution does not solve another variant of the same environment.
To screen for trivial solutions, we test $1{,}000$ random action sequences per variant; a variant solved by $5$ or more is returned for revision.
Builders refine and resubmit drafts that fail the checks, or discard them.

\textbf{Attacks and hardening.}
A second coding agent attacks each environment, searching for solutions that bypass its intended insight.
These include a fixed action plan that succeeds without looking, or an answer from one variant that also solves another.
When an attack succeeds, a third agent hardens the environment to remove the shortcut.
The automated checks and agent attacks screen for such shortcuts rather than establish that every possible solution requires the intended insight.

\textbf{Human playtesting.}
During development, human playtesting helps validate the shared engine and interactive parts.
Completed environments that pass the checks and attacks are then examined through play: each was first played by a member of our team, followed by two playtesters who each played every environment once, assigned different variants where available.
This stage assesses whether the goals and mechanisms can be discovered through play and identifies environments that are unsuitable for the benchmark, including those requiring precise timing or whose construction does not make sense to players.

\subsection{Validation}

For the 283 environments in \benchname, we examine whether the tasks require agents to infer and exploit unfamiliar mechanisms through interaction.
We ask two questions:
1) \emph{Can the task be solved using the available actions and observations?}
    Recorded solutions verify that all 283 tasks can be completed through the available interface, while human playtesting assesses whether their goals and interactions can be discovered through play.
2) \emph{Are the interactive mechanisms unfamiliar?}
    Mechanism quizzes test what agents know before seeing an environment and what they learn through play.

\begin{figure}[!htbp]
\centering
\def\flintQuizSplitColumns{6}
\def\flintQuizSplitChance{25.6}
\def\flintQuizSplitPanels#1{%
\begin{axis}[flint quiz split, name=splitneon, title={\geminineon}, ylabel={Quiz Accuracy}]%
  \flintQuizSplitChrome%
  \addplot[flint neon, flint unsolved=flintNeon, flint interval] table[x=x, y=neonUnsolved, y error minus=neonUnsolvedLow, y error plus=neonUnsolvedHigh] {#1};%
  \addplot[flint neon, flint interval] table[x=x, y=neonSolved, y error minus=neonSolvedLow, y error plus=neonSolvedHigh] {#1};%
\end{axis}%
\begin{axis}[flint quiz split, name=splitargon, at={(splitneon.south east)}, anchor=south west, xshift=\flintQuizSplitGap, title={\geminiargon}, yticklabels={}]%
  \flintQuizSplitChrome%
  \addplot[flint argon, flint unsolved=flintArgon, flint interval] table[x=x, y=argonUnsolved, y error minus=argonUnsolvedLow, y error plus=argonUnsolvedHigh] {#1};%
  \addplot[flint argon, flint interval] table[x=x, y=argonSolved, y error minus=argonSolvedLow, y error plus=argonSolvedHigh] {#1};%
\end{axis}%
\begin{axis}[flint quiz split, name=splitastra, at={(splitargon.south east)}, anchor=south west, xshift=\flintQuizSplitGap, title={\gptastra}, yticklabels={}]%
  \flintQuizSplitChrome%
  \addplot[flint astra, flint unsolved=flintAstra, mark size=2.5pt, flint interval] table[x=x, y=astraUnsolved, y error minus=astraUnsolvedLow, y error plus=astraUnsolvedHigh] {#1};%
  \addplot[flint astra, flint interval] table[x=x, y=astraSolved, y error minus=astraSolvedLow, y error plus=astraSolvedHigh] {#1};%
\end{axis}%
\begin{axis}[flint quiz split, name=splitopus55, at={(splitastra.south east)}, anchor=south west, xshift=\flintQuizSplitGap, title={\opusfivefive}, yticklabels={}]%
  \flintQuizSplitChrome%
  \addplot[flint opus55, flint unsolved=flintOpusFiveFive, flint interval] table[x=x, y=opus55Unsolved, y error minus=opus55UnsolvedLow, y error plus=opus55UnsolvedHigh] {#1};%
  \addplot[flint opus55, flint interval] table[x=x, y=opus55Solved, y error minus=opus55SolvedLow, y error plus=opus55SolvedHigh] {#1};%
\end{axis}%
\begin{axis}[flint quiz split, name=splitsonnet55, at={(splitopus55.south east)}, anchor=south west, xshift=\flintQuizSplitGap, title={\sonnetfivefive}, yticklabels={}]%
  \flintQuizSplitChrome%
  \addplot[flint sonnet55, flint unsolved=flintSonnetFiveFive, flint interval] table[x=x, y=sonnet55Unsolved, y error minus=sonnet55UnsolvedLow, y error plus=sonnet55UnsolvedHigh] {#1};%
  \addplot[flint sonnet55, flint interval] table[x=x, y=sonnet55Solved, y error minus=sonnet55SolvedLow, y error plus=sonnet55SolvedHigh] {#1};%
\end{axis}%
\begin{axis}[flint quiz split, name=splitopus, at={(splitsonnet55.south east)}, anchor=south west, xshift=\flintQuizSplitGap, title={\opus}, yticklabels={}]%
  \flintQuizSplitChrome%
  \addplot[flint opus, flint unsolved=flintOpus, flint interval] table[x=x, y=opusUnsolved, y error minus=opusUnsolvedLow, y error plus=opusUnsolvedHigh] {#1};%
  \addplot[flint opus, flint interval] table[x=x, y=opusSolved, y error minus=opusSolvedLow, y error plus=opusSolvedHigh] {#1};%
\end{axis}%
\begin{axis}[flint quiz split, name=splitsol, at={(splitneon.south west)}, anchor=north west, yshift=-\flintQuizSplitRowGap, title={\gptsol}, ylabel={Quiz Accuracy}]%
  \flintQuizSplitChrome%
  \addplot[flint sol, flint unsolved=flintSol, mark size=2.5pt, flint interval] table[x=x, y=solUnsolved, y error minus=solUnsolvedLow, y error plus=solUnsolvedHigh] {#1};%
  \addplot[flint sol, flint interval] table[x=x, y=solSolved, y error minus=solSolvedLow, y error plus=solSolvedHigh] {#1};%
\end{axis}%
\begin{axis}[flint quiz split, name=splitkimi31, at={(splitsol.south east)}, anchor=south west, xshift=\flintQuizSplitGap, title={\kimithreeonepro}, yticklabels={}]%
  \flintQuizSplitChrome%
  \addplot[flint kimi31, flint unsolved=flintKimiThreeOne, flint interval] table[x=x, y=kimi31Unsolved, y error minus=kimi31UnsolvedLow, y error plus=kimi31UnsolvedHigh] {#1};%
  \addplot[flint kimi31, flint interval] table[x=x, y=kimi31Solved, y error minus=kimi31SolvedLow, y error plus=kimi31SolvedHigh] {#1};%
\end{axis}%
\begin{axis}[flint quiz split, name=splitopus48, at={(splitkimi31.south east)}, anchor=south west, xshift=\flintQuizSplitGap, title={\opusfoureight}, yticklabels={}]%
  \flintQuizSplitChrome%
  \addplot[flint opus48, flint unsolved=flintOpusFourEight, flint interval] table[x=x, y=opus48Unsolved, y error minus=opus48UnsolvedLow, y error plus=opus48UnsolvedHigh] {#1};%
  \addplot[flint opus48, flint interval] table[x=x, y=opus48Solved, y error minus=opus48SolvedLow, y error plus=opus48SolvedHigh] {#1};%
\end{axis}%
\begin{axis}[flint quiz split, name=splitkimi, at={(splitopus48.south east)}, anchor=south west, xshift=\flintQuizSplitGap, title={\kimi}, yticklabels={}]%
  \flintQuizSplitChrome%
  \addplot[flint kimi, flint unsolved=flintKimi, flint interval] table[x=x, y=kimiUnsolved, y error minus=kimiUnsolvedLow, y error plus=kimiUnsolvedHigh] {#1};%
  \addplot[flint kimi, flint interval] table[x=x, y=kimiSolved, y error minus=kimiSolvedLow, y error plus=kimiSolvedHigh] {#1};%
\end{axis}%
\begin{axis}[flint quiz split, name=splitqwen, at={(splitkimi.south east)}, anchor=south west, xshift=\flintQuizSplitGap, title={\qwen}, yticklabels={}]%
  \flintQuizSplitChrome%
  \addplot[flint qwen, flint unsolved=flintQwen, flint interval] table[x=x, y=qwenUnsolved, y error minus=qwenUnsolvedLow, y error plus=qwenUnsolvedHigh] {#1};%
  \addplot[flint qwen, flint interval] table[x=x, y=qwenSolved, y error minus=qwenSolvedLow, y error plus=qwenSolvedHigh] {#1};%
\end{axis}%
}
\pgfplotstableread{figs/data/quiz_split.dat}\flintQuizSplit
\def\flintQuizSplitGap{14pt}
\pgfmathsetlengthmacro{\flintQuizSplitSpan}{\linewidth-46pt}
\pgfmathsetlengthmacro{\flintQuizSplitWidth}{(\flintQuizSplitSpan-(\flintQuizSplitColumns-1)*\flintQuizSplitGap)/\flintQuizSplitColumns}
\def\flintQuizSplitRowGap{38pt}
\pgfplotsset{
  flint quiz split/.style={flint axis, width=\flintQuizSplitWidth, height=58pt,
    xmin=-0.3, xmax=6.3, xtick={0,...,6}, xticklabels={Blind,Start,20\%,40\%,60\%,80\%,End},
    xticklabel style={font=\scriptsize, text=black, rotate=65, anchor=east},
    ymin=0, ymax=100, ytick={0,25,50,75,100}, yticklabel={\pgfmathprintnumber[fixed, precision=0]{\tick}\%},
    title style={font=\scriptsize, text=black,
      at={(axis description cs:0.5,1)}, anchor=base, yshift=2pt}},
  flint unsolved/.style={dotted, mark options={solid, fill=white, draw=#1, line width=0.6pt}},
  flint interval/.style={error bars/.cd, y dir=none},
}
\newcommand{\flintQuizSplitChrome}{\draw[flintAxis, line width=0.4pt] (axis cs:-0.3,\flintQuizSplitChance) -- (axis cs:6.3,\flintQuizSplitChance);}
\begin{tikzpicture}
\flintQuizSplitPanels{\flintQuizSplit}
\end{tikzpicture}

\vspace{.6pt}
{\sffamily\footnotesize Timeline\quad
\scriptsize(
  \tikz[baseline=-0.6ex]{\draw[flintAxis!60!black, line width=0.9pt] (0,0) -- (14pt,0); \fill[flintAxis!60!black] (7pt,0) circle (1.6pt);}\ Solved variants
  \quad
  \tikz[baseline=-0.6ex]{\draw[flintAxis!60!black, line width=0.9pt, dotted] (0,0) -- (14pt,0); \filldraw[fill=white, draw=flintAxis!60!black, line width=0.6pt] (7pt,0) circle (1.6pt);}\ Unsolved variants
  \quad\tikz[baseline=-0.6ex]{\draw[flintAxis,line width=.4pt] (0,0) -- (14pt,0); } Chance)}
\vspace{-0.4em}
\caption{\textbf{Mechanism understanding through interaction.}
We quiz agents about the mechanism before, during, and after each evaluation episode. Each curve uses the same environment variants at every checkpoint.
Models are sorted by performance on \benchname, from left to right, then top to bottom.
``Blind'' precedes any view of the environment; ``Start'' uses only the opening view. The intermediate checkpoints are fractions of the episode's actions.
Solid curves show solved variants and dotted curves show unsolved variants; the horizontal line marks chance accuracy.
For all eleven models, quiz accuracy improves more from Start to End on solved variants than on unsolved variants.
}
\label{fig:quiz_split}
\end{figure}
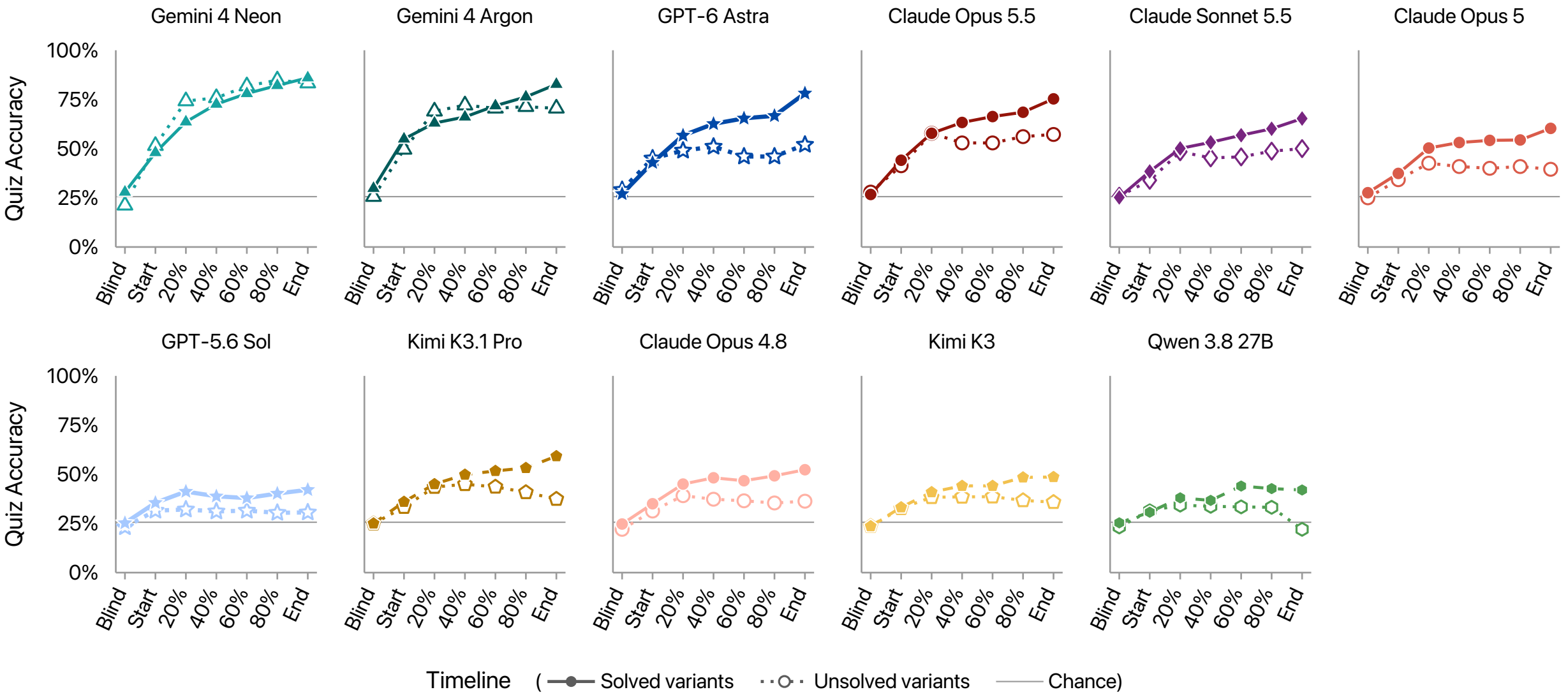

\textbf{Mechanism understanding through interaction.}
We quiz agents about the environments before, during, and after their evaluation episodes.
    The quiz asks multiple-choice questions about the environment's mechanism, such as which part drives another or what an action does. Each answer is verified in the simulator.
    For example, \opusfivefive answers mechanism questions near chance level before seeing the environment ($27\%$, against $26\%$ for guessing), and from the environment's first view, \emph{without interactive exploration}, it answers $44\%$ correctly.
    After playing the environment, it answers $73\%$ correctly.
    \Fig{quiz_split} tracks quiz accuracy through play, separately for the environment variants each agent solves and those it does not, using the same set of variants at every checkpoint within each group.
    Across the evaluated agents, accuracy improves more from the first view to the end of play on solved tasks than on unsolved tasks.
    For example, \opusfivefive improves from $44\%$ to $75\%$ on solved tasks, compared with $41\%$ to $57\%$ on unsolved tasks; \gptastra improves from $43\%$ to $78\%$ and from $45\%$ to $52\%$, respectively.
    For \geminineon, accuracy rises from $48\%$ to $86\%$ on its 808 solved variants and from $52\%$ to $83\%$ on its 16 unsolved variants.
    \geminineon reaches its output-token limit before answering $26\%$ of its first-view questions, and these count as wrong (\Appendix{quiz-success}).
    On the questions it answers, accuracy rises from $65\%$ to $87\%$ on solved variants and from $68\%$ to $83\%$ on unsolved variants.
    Agents can therefore acquire knowledge of a mechanism without solving the task. The larger gains on solved tasks suggest that successful play is associated with better mechanism understanding.
    The gains over the opening view indicate that agents learn solution-relevant properties through interaction.
    Knowledge also transfers across variants. Under limits of 15 minutes and \$20 per play, notes of up to 200 characters raise \opusfivefive's solve rate on later variants from $37\%$ to $50\%$ (\Appendix{memento}).

\textbf{Better exploration or better interpretation?}
On environment variants they solve, all eleven models answer more mechanism questions correctly after playing than from the opening view alone (\Fig{quiz_split}).
Do newer models gather more informative observations during play, or are they better at interpreting what they see?
To separate these contributions, we let each model in a pair answer the quiz from either its own play or the other model's play.
\Tab{quiz_swap} reports accuracy at the end of play.
For compatibility, we disable reading of recorded thinking tokens for the Opus models in this experiment; it is enabled in the quizzes in \Fig{quiz_split}.
For the Opus models, accuracy depends primarily on the interpreter.
Across the two explorers, \opus scores $48.0$--$49.0\%$, while \opusfivefive scores $62.2$--$63.8\%$.
The GPT models show gains in both interpretation and exploration.
On \gptsol's observations, switching the interpreter from \gptsol to \gptastra raises accuracy from $35.4\%$ to $56.5\%$. With \gptastra as the explorer, both interpreters score higher: \gptsol reaches $42.0\%$ and \gptastra reaches $76.0\%$.
These results suggest that \opusfivefive's gains in mechanism understanding largely come from better interpretation, while \gptastra also benefits from the evidence gathered during its own exploration.
\begin{table}[!htbp]
\centering
\setlength{\tabcolsep}{4pt}
\newcommand{\swapcorner}{%
  \begin{tikzpicture}[baseline=5.5pt,every node/.append style={font=\rmfamily\fontsize{7}{8}\selectfont}]
    \path[use as bounding box] (0,0) rectangle (61pt,16pt);
    \draw[black!45,line width=.4pt] (0,16pt) -- (61pt,0);
    \node[anchor=north east,inner sep=0pt] at (61pt,16pt) {Interpreter};
    \node[anchor=south west,inner sep=0pt] at (0,0) {Explorer};
  \end{tikzpicture}}
\definecolor{swapLow}{HTML}{F5FAF8}
\definecolor{swapHigh}{HTML}{68B4AA}
\resizebox{.90\linewidth}{!}{%
\begin{tabular}{@{}lcc@{\qquad}lcc@{}}
\swapcorner & Claude Opus 5 & Claude Opus 5.5 & \swapcorner & GPT-5.6 Sol & GPT-6 Astra \\
\cmidrule(r){1-3}\cmidrule(l){4-6}
Claude Opus 5 & \cellcolor{swapHigh!38!swapLow}49.0\% & \cellcolor{swapHigh!64!swapLow}62.2\% & GPT-5.6 Sol & \cellcolor{swapHigh!11!swapLow}35.4\% & \cellcolor{swapHigh!53!swapLow}56.5\% \\
Claude Opus 5.5 & \cellcolor{swapHigh!36!swapLow}48.0\% & \cellcolor{swapHigh!68!swapLow}\textbf{63.8\%} & GPT-6 Astra & \cellcolor{swapHigh!24!swapLow}42.0\% & \cellcolor{swapHigh!92!swapLow}\textbf{76.0\%} \\
\cmidrule(r){1-3}\cmidrule(l){4-6}
\end{tabular}}
\setlength{\abovecaptionskip}{4pt}
\caption{\textbf{Quiz accuracy at the end of play.} The explorer plays the environment. The interpreter answers the quiz using the explorer's observations. Darker shading indicates higher accuracy on a common scale. The diagonal gives each model's accuracy when interpreting its own play.
For compatibility between \opus and \opusfivefive, their interpreters cannot read recorded thinking tokens in this experiment; they can in \Fig{quiz_split}.
}
\label{tbl:quiz_swap}
\end{table}

\FloatBarrier
\section{Environment Variants and Consistency}
\label{app:room-versions}
\label{sec:gensys-families}
\begin{figure}[!htbp]
\centering
\includegraphics[width=.9\linewidth]{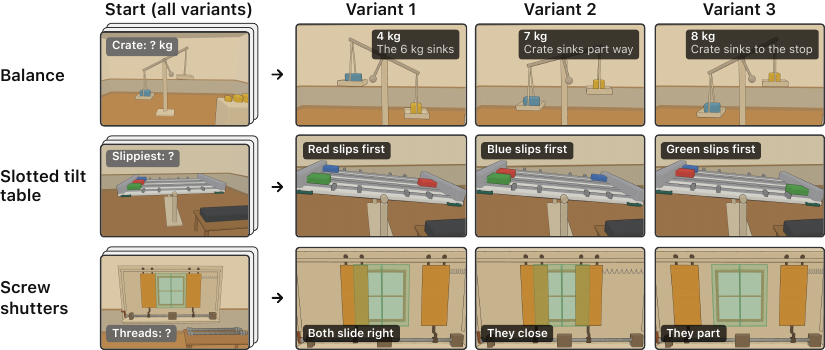}
\vspace{-0.6em}
\caption{
\textbf{Variants of an environment.}
Three environments (rows) with three variants each (columns). The variants share an opening view (left), but interaction reveals different properties: the crate's weight when a 6\,kg weight is placed on the other pan (top), how each box grips when the table is lifted one stop (middle), and the rods' thread directions when spare rod A is fitted and the crank turned (bottom).
}
\label{fig:generator_variants}
\end{figure}

Of the 283 environments, 267 have three or more variants that share a physical mechanism but change properties that affect the solution, such as which piece to use, how much to turn, or the order of actions.
The orchestrating agent specifies these differences in its brief, and the builder creates the variants and records a solution for each.
The differences are visible or discoverable through interaction, while the surrounding context is kept similar.
For example, variants of a balance differ in a crate's weight, which the agent can determine by weighing it (\Fig{generator_variants}).
We check that each recorded solution does not solve another variant of the same environment.

\textbf{Learning variant-specific properties.}
The mechanism quiz provides additional evidence that agents learn variant-specific properties through interaction.
On questions whose correct answer differs between variants, \opusfivefive answers $47\%$ correctly from the first view and $75\%$ after play.
These scores use the same 820 environment variants with quizzes at every checkpoint, pooling accuracy over 1,967 mechanism questions whose answers vary across variants.
The improvement suggests that play helps the agent determine which variant it faces.

\begin{figure}[!htbp]
\centering
\input{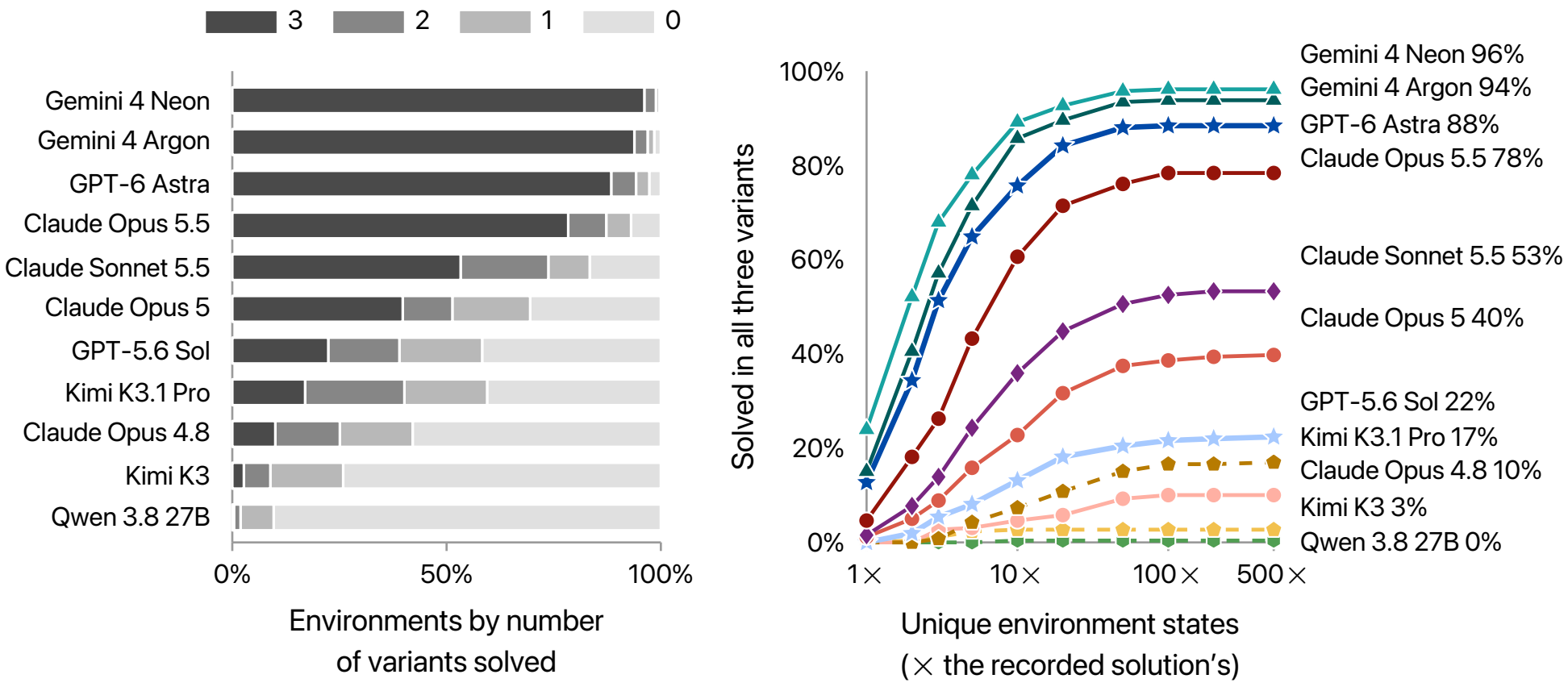}
\pgfplotstableread{figs/data/eval_variants.dat}\flintVariants
\pgfplotstableread{figs/data/eval_variants_curve.dat}\flintVariantsCurve
\definecolor{flintVariantsThree}{HTML}{4A4A4A}
\definecolor{flintVariantsTwo}{HTML}{868686}
\definecolor{flintVariantsOne}{HTML}{B8B8B8}
\definecolor{flintVariantsNone}{HTML}{E0E0E0}
\pgfplotsset{flint variants segment/.style={fill=#1, draw=white, line width=0.6pt}}
\begin{tikzpicture}
\begin{axis}[flint axis, flint variants bars, name=bars, width=100pt, height=110pt,
  xbar stacked, y dir=reverse,
  ymajorgrids=false, xmajorgrids=false, axis on top=false,
  xmin=0, xmax=100, xtick={0,50,100}, xticklabel={\pgfmathprintnumber{\tick}\%},
  xlabel={Environments by number\\of variants solved}, xlabel style={align=center},
  area legend, legend columns=4,
  legend style={draw=none, fill=none, font=\scriptsize, text=black, at={(0.5,1.04)}, anchor=south,
    /tikz/every even column/.append style={column sep=0.5em}},
]
  \addplot[flint variants segment=flintVariantsThree] table[x=k3, y=row] {\flintVariants};
  \addlegendentry{3}
  \addplot[flint variants segment=flintVariantsTwo] table[x=k2, y=row] {\flintVariants};
  \addlegendentry{2}
  \addplot[flint variants segment=flintVariantsOne] table[x=k1, y=row] {\flintVariants};
  \addlegendentry{1}
  \addplot[flint variants segment=flintVariantsNone] table[x=k0, y=row] {\flintVariants};
  \addlegendentry{0}
\end{axis}
\begin{axis}[flint axis, at={(bars.south east)}, anchor=south west, xshift=48pt, width=95pt, height=110pt,
  xmode=log, log basis x=10, xmin=1, xmax=500, xtick={1,10,100,500},
  xticklabels={1$\times$,10$\times$,100$\times$,500$\times$},
  ymin=0, ymax=100, ytick={0,20,...,100}, yticklabel={\pgfmathprintnumber[fixed, precision=0]{\tick}\%},
  xlabel={Unique environment states\\($\times$ the recorded solution's)}, xlabel style={align=center},
  ylabel={Solved in all three variants},
]
  \flintEvalVariantsCurves{\flintVariantsCurve}
\end{axis}
\end{tikzpicture}
\vspace{-0.6em}
\caption{
\textbf{Solving every variant of an environment.}
All models are evaluated on variants 0, 1, and 2 of the same \flintEvalVariantsRooms{} environments.
\emph{Left:} the share of environments solved in all three variants, in two, in one and in none.
\emph{Right:} an environment counts as solved only if all three variants are solved within the given multiple of their recorded solutions' unique state counts. The percentages beside model names give their shares of environments solved in all three variants.
}
\label{fig:variants}
\end{figure}

\textbf{Consistency across variants.}
\Fig{variants} evaluates the 259 environments for which every model has a completed, non-refused episode in each of variants 0, 1, and 2.
We use these three variants of each environment so that all models face the same test of consistency.
\geminineon, \geminiargon, \gptastra, and \opusfivefive solve all three variants of $96.1\%$, $93.8\%$, $88.4\%$, and $78.4\%$ of these environments, respectively.
Their mean solve rates on individual variants are $98.2\%$, $96.4\%$, $93.3\%$, and $86.2\%$.
Thus, strong performance largely carries across variants, although solving one variant does not guarantee solving the others.

\section{Authoring Statistics}
\label{app:gen-stats}
The workflow in \Sec{gensys} built most of the environments in 16 rounds of 3 to 56 environments each (\Tab{authoring_stats}).
Of the 298 briefs these rounds selected for building, 295 became environments that passed the automated curation.
Of the other three, one was dropped during building, one was built but then cut because it repeated another environment's mechanism, and one was still being hardened when we froze the benchmark.
Ten more environments were built without a brief, alongside the engine or a new kind of part.
Of the resulting 305 environments, attacks breached 192, which hardening agents then revised 290 times in all.
Human curation then retired 22 environments (\Sec{curation}), leaving the 283 in \benchname. Eight more, built on an early version of the fire mechanism, were dropped with that version before human curation and are not counted.

Agents worked in parallel: in the first round, builder agents built 56 environments within 4.5 hours of receiving their briefs, and in a later pass that gave 132 early environments three variants each, up to 48 agents ran at once.
All 305 environments were built, and every breach hardened, within 10.5 days of starting work on the engine.
We did not log the cost of authoring.

\begin{table}[!htbp]
    \sidecaption{%
        \caption{%
        \textbf{Authoring statistics.}
        Outcomes of the 16 rounds of the workflow in \Sec{gensys}, plus ten environments built without a brief, alongside the engine or a new kind of part.
        An environment counts as breached if a hardening agent revised it after an attack.
        Shares are of the 305 environments that passed the automated curation.
        Days are counted from the start of work on the engine to the last hardening.
        }
        \label{tbl:authoring_stats}}{%
        \small
        \setlength{\tabcolsep}{4pt}%
        \begin{tabular}{@{}lrr@{}}
            \toprule
            & Count & Share \\
            \midrule
            Briefs selected for building   & 298 & \\
            Passed automated curation      & 305 & $100\%$ \\
            \quad from a brief             & 295 & \\
            \quad without a brief          & 10  & \\
            Breached, then hardened        & 192 & $63\%$ \\
            Retired in human curation      & 22  & $7\%$ \\
            Kept in \benchname             & 283 & $93\%$ \\
            \midrule
            Rounds                         & \multicolumn{2}{r@{}}{16} \\
            Hardening revisions            & \multicolumn{2}{r@{}}{290} \\
            Days from start of engine work & \multicolumn{2}{r@{}}{10.5} \\
            \bottomrule
        \end{tabular}}
\end{table}

\section{Cost Calculation}
\label{app:cost-eq}

We measure inference cost in USD by summing API-equivalent request costs within each episode.
For request $t$, let $I_t$, $R_t$, $W_t$, and $O_t$ denote uncached input tokens, cache-read tokens, cache-write tokens, and output tokens, respectively.
Input counts include image tokens, and output counts include reasoning tokens exactly once.
Given the corresponding rates $p_{m,t}^{I},p_{m,t}^{R},p_{m,t}^{W},p_{m,t}^{O}$ for model $m$, in USD per million tokens,
\begin{equation}
  c_{m,t}=10^{-6}\left(p_{m,t}^{I}I_t+p_{m,t}^{R}R_t+p_{m,t}^{W}W_t+p_{m,t}^{O}O_t\right),
  \qquad C_m=\sum_t c_{m,t}.
  \label{eq:agent-cost}
\end{equation}
\Tab{inference-rates} lists the rates used in evaluation.
For GPT models, the higher rates apply to the whole request when total input length $N_t=I_t+R_t+W_t$ exceeds $272{,}000$ tokens.
Cache writes use the five-minute rate where applicable.

For self-hosted \kimi and \kimithreeonepro, we price recorded token usage at API-equivalent rates.
The \kimi rates use \$0.15 per CNY; its server reports no cache reads, so all prompt tokens are charged as uncached.
An API with caching could charge less.
GPT episodes accessed through subscription authentication are also assigned API-equivalent costs.

Human cost is active play time at \$25 per hour, including earlier attempts at the same environment variant up to the first successful attempt.
For SCE, the reference is the cheapest successful human play of the exact environment variant.
Variants without such a reference are excluded from SCE, but retained in solve rate.
At a limit $B$, episodes that fail or cost more than $B$ receive zero for both metrics.
Lower-budget results are computed from recorded episodes, without rerunning agents under a different budget prompt.

\begin{table}[htbp]
\centering
\caption{\textbf{Inference rates used in evaluation.} Prices are in USD per million tokens. A dash indicates that no separate cache-write charge is recorded.}
\label{tbl:inference-rates}
\small
\setlength{\tabcolsep}{4pt}
\begin{tabular}{lrrrr}
\toprule
Agent & Input & Cache read & Cache write & Output \\
\midrule
\geminineon & 3.00 & 0.15 & --- & 15.00 \\
\geminiargon & 4.00 & 0.20 & --- & 20.00 \\
\gptastra ($N_t\leq272$k) & 10.00 & 1.00 & 12.50 & 50.00 \\
\gptastra ($N_t>272$k) & 20.00 & 2.00 & 25.00 & 75.00 \\
\opusfivefive & 4.00 & 0.20 & 5.00 & 20.00 \\
\sonnetfivefive & 2.00 & 0.20 & 2.50 & 10.00 \\
\opus & 5.00 & 0.50 & 6.25 & 25.00 \\
\gptsol ($N_t\leq272$k) & 4.00 & 0.40 & 5.00 & 20.00 \\
\gptsol ($N_t>272$k) & 8.00 & 0.80 & 10.00 & 30.00 \\
\kimithreeonepro & 2.00 & 0.20 & 2.00 & 10.00 \\
\opusfoureight & 5.00 & 0.50 & 6.25 & 25.00 \\
\kimi & 3.00 & 0.30 & 3.00 & 15.00 \\
\qwen & 0.425 & 0.085 & --- & 2.55 \\
\bottomrule
\end{tabular}
\end{table}

\section{Performance by Cost Limit}
\label{app:budget-results}
\Tab{budget-solve} reports solve rates for all eleven models and human playtesters at limits of \$20, \$100, and \$200 per episode.
\Tab{budget-sce} reports model SCE at the same limits. As in \Fig{quant}, we average over evaluated variants within each environment, then over environments.
\begin{table}[!htbp]\centering
{\small\setlength{\tabcolsep}{1pt}\noindent\begin{tabular*}{\linewidth}{@{}l@{\extracolsep{\fill}}cccccccccccc@{}}\toprule
\textbf{Limit} & Human & Neon & Argon & Astra & Opus5.5 & Sonnet5.5 & Opus5 & Sol & Kimi-K3.1 & Opus4.8 & Kimi-K3 & Qwen3.8\\\midrule
\textbf{\$20} & 92.93 & \textbf{93.29} & 83.78 & 85.16 & 57.33 & 43.64 & 18.08 & 29.27 & 15.37 & 3.98 & 4.45 & 3.68\\
\textbf{\$100} & 92.93 & \textbf{97.64} & 94.70 & 91.76 & 77.83 & 62.90 & 36.16 & 40.16 & 30.42 & 11.87 & 9.89 & 4.39\\
\textbf{\$200} & 92.93 & \textbf{98.00} & 95.64 & 92.34 & 82.80 & 69.11 & 43.85 & 40.16 & 34.75 & 18.88 & 12.13 & 4.39\\
\bottomrule\end{tabular*}}\par
\caption{\textbf{Solve rate (\%) by cost limit.} Entries give the percentage of tasks solved. Human play time is valued at \$25 per hour.}
\label{tbl:budget-solve}
\end{table}
\begin{table}[!htbp]\centering
{\small\setlength{\tabcolsep}{1pt}\noindent\begin{tabular*}{\linewidth}{@{}l@{\extracolsep{\fill}}ccccccccccc@{}}\toprule
\textbf{Limit} & Neon & Argon & Astra & Opus5.5 & Sonnet5.5 & Opus5 & Sol & Kimi-K3.1 & Opus4.8 & Kimi-K3 & Qwen3.8\\\midrule
\textbf{\$20} & \textbf{0.5091} & 0.2689 & 0.3216 & 0.1773 & 0.1201 & 0.0199 & 0.0780 & 0.0168 & 0.0034 & 0.0045 & 0.0080\\
\textbf{\$100} & \textbf{0.5121} & 0.2763 & 0.3250 & 0.1838 & 0.1252 & 0.0232 & 0.0803 & 0.0202 & 0.0044 & 0.0050 & 0.0081\\
\textbf{\$200} & \textbf{0.5121} & 0.2764 & 0.3252 & 0.1847 & 0.1259 & 0.0238 & 0.0803 & 0.0207 & 0.0048 & 0.0051 & 0.0081\\
\bottomrule\end{tabular*}}\par
\caption{\textbf{Success-weighted cost efficiency (SCE) by cost limit.} Each model episode is scored relative to a successful human play of the same environment variant.}
\label{tbl:budget-sce}
\end{table}

\FloatBarrier
\section{Mechanism Understanding and Task Success}
\label{app:quiz-success}

\begin{figure}[!htbp]
\centering
\includegraphics[width=.85\linewidth]{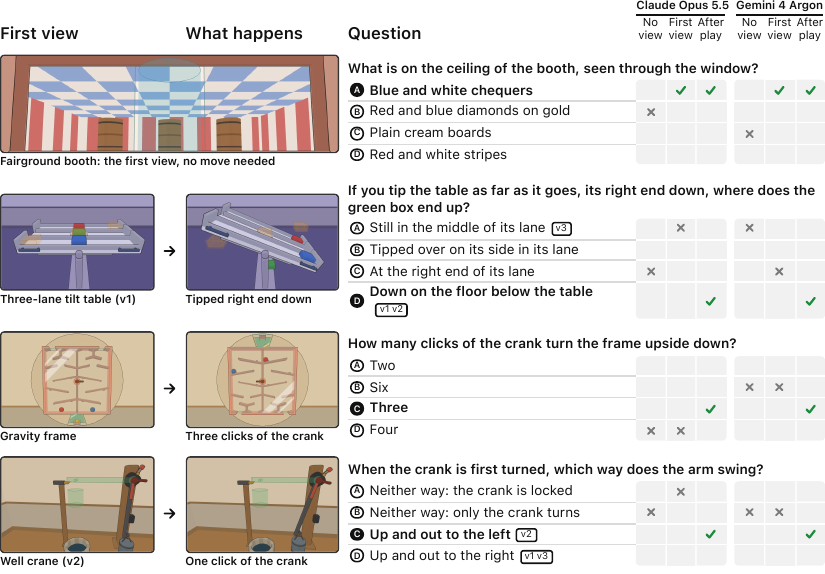}
\caption{\textbf{Example quiz questions.}
Each environment has five to eight multiple-choice questions about its goal, objects, and mechanism. The examples show the opening view, an action that reveals the answer, and responses by \opusfivefive and \geminiargon. Tags v1, v2, and v3 indicate answers that differ across variants. Mechanism questions test effects of actions or properties that may require interaction to discover.}
\label{fig:quiz_examples}
\end{figure}

\begin{figure}[!htbp]
\centering
\input{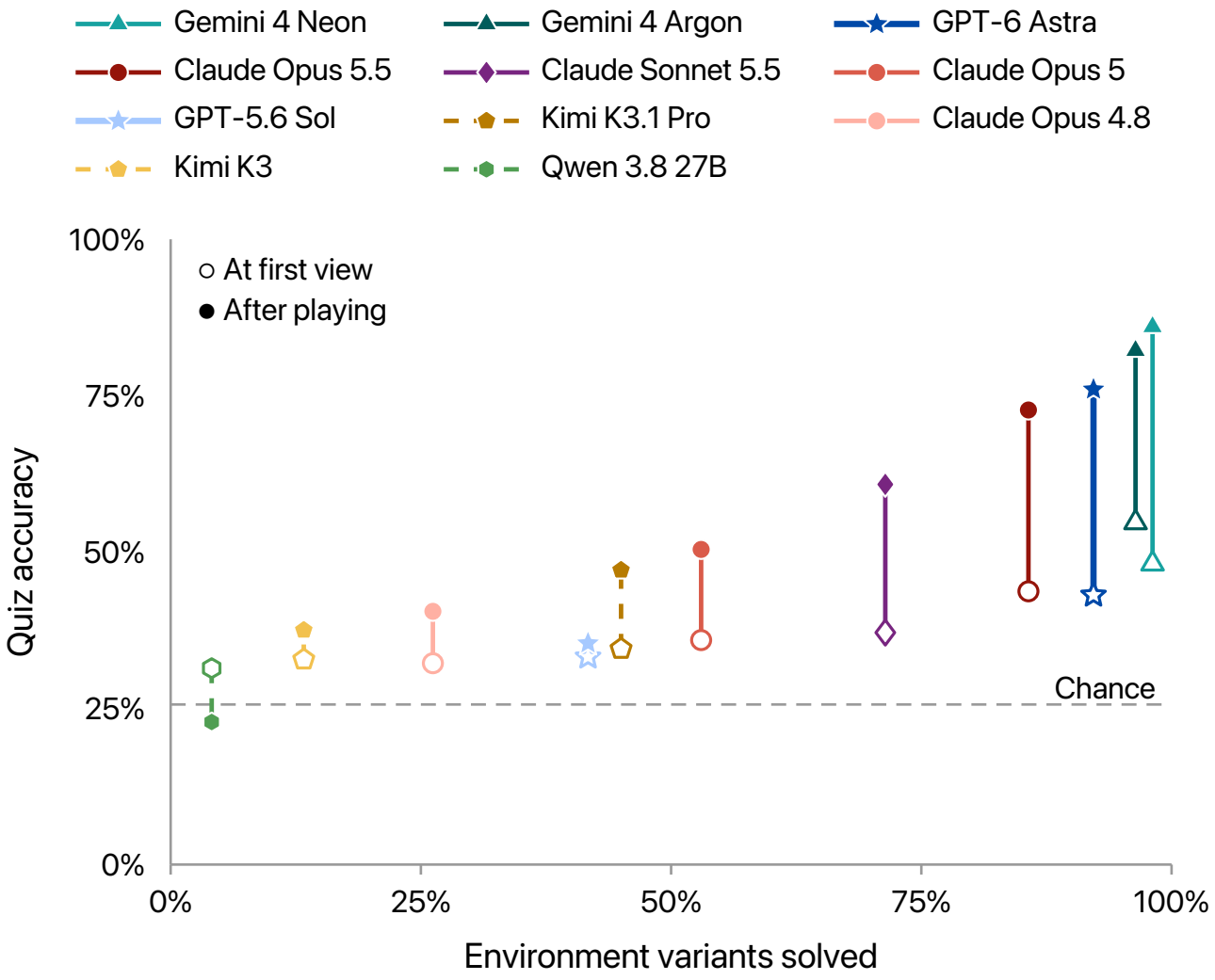}
\flintQuizSolveLegendRow\par\vspace{3pt}
\begin{tikzpicture}
\begin{axis}[flint axis, width=200pt, height=125pt,
  xmin=0, xmax=100, xtick={0,25,50,75,100}, xticklabel={\pgfmathprintnumber{\tick}\%},
  ymin=0, ymax=100, ytick={0,25,50,75,100}, yticklabel={\pgfmathprintnumber{\tick}\%},
  xlabel={Environment variants solved}, ylabel={Quiz accuracy}]
  \draw[flintAxis, densely dashed, line width=0.5pt] (axis cs:0,\flintQuizSolveChance) -- (axis cs:100,\flintQuizSolveChance);
  \node[flint note, anchor=south east] at (axis cs:99,\flintQuizSolveChance) {Chance};
  \node[flint note, anchor=north west, align=left] at (axis cs:2,98) {$\circ$ At first view\\$\bullet$ After playing};
  \flintQuizAcross
\end{axis}
\end{tikzpicture}
\vspace{-0.6em}
\caption{\textbf{Mechanism understanding and task success.}
Open and filled markers show first-view and post-play quiz accuracy for episodes from the \$500 evaluation.
Within each model, all checkpoints use the same variants, including successful and unsuccessful episodes.
The horizontal coordinate counts solved variants equally; accuracy is pooled over their mechanism questions.
The matched sets can differ between models.
The dashed line marks mean chance accuracy.
Unanswered questions count as wrong; they lower the first-view accuracy of \geminineon and the post-play accuracy of \qwen.}
\label{fig:quiz_solve}
\end{figure}

\Fig{quiz_examples} shows questions about the goal, visible objects, and mechanisms of an environment. The analyses in \Appendix{unit-tests} and here use the mechanism questions.
\Fig{quiz_solve} compares mechanism-quiz accuracy with solve rate using episodes from the \$500 evaluation.
The stronger frontier models show large gains from the first view to the end of play: \geminineon improves from $48.1\%$ to $86.0\%$, \gptastra from $43.1\%$ to $76.0\%$, and \opusfivefive from $43.7\%$ to $72.7\%$.
A question left unanswered counts as wrong. This matters most for \geminineon, which reaches its limit of 65{,}536 output tokens before answering $25.7\%$ of its first-view mechanism questions, $9.2\%$ of them $20\%$ of the way through play, and $1.0\%$ after play.
For comparison, \gptsol improves from $33.2\%$ to $35.4\%$.
Better mechanism understanding accompanies successful play, although this comparison does not establish causality.

\FloatBarrier
\section{Additional Efficiency Analyses}
\label{app:efficiency}

\subsection{Exploration Measured by Unique States}
\label{app:unique-states}
\begin{figure}[!htbp]
\centering
\input{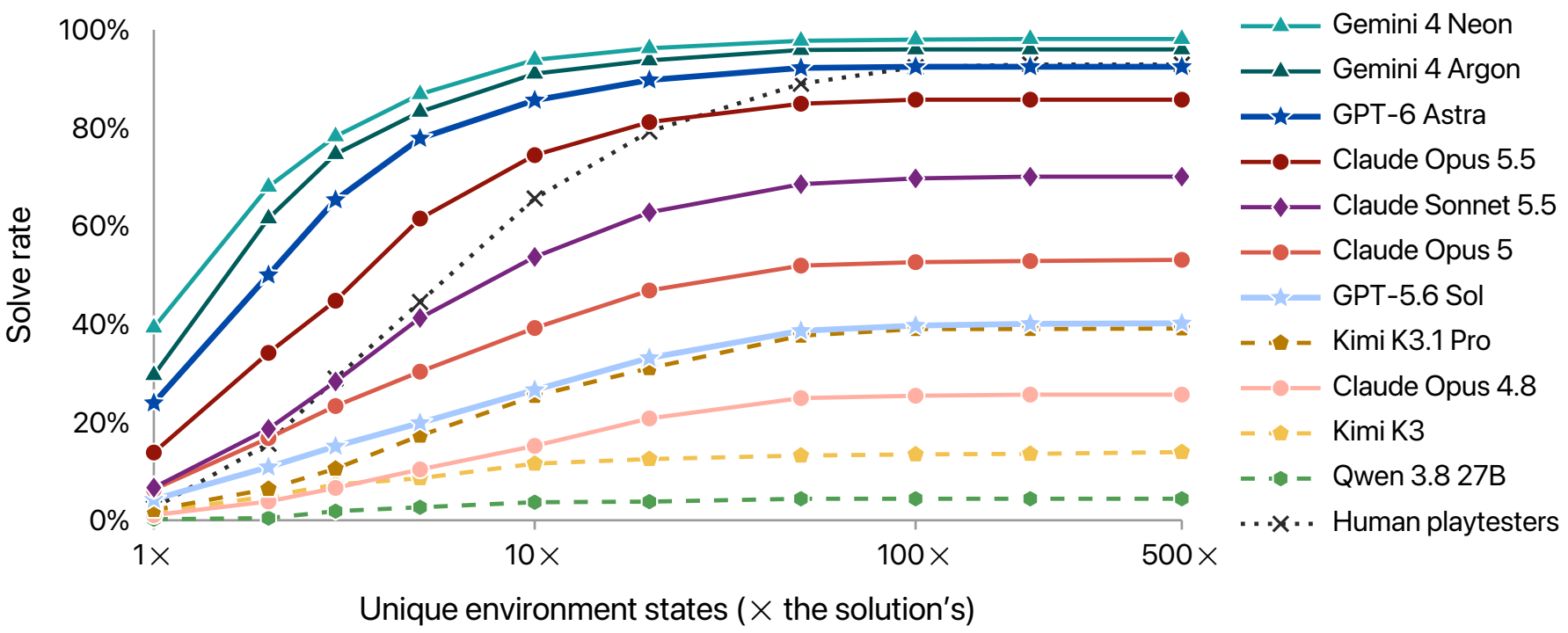}
\pgfplotstableread{figs/data/eval_states_curve.dat}\flintStates
\begin{tikzpicture}
\begin{axis}[flint eval curves, width=220pt, height=105pt,
  xmode=log, log basis x=10, xmin=1, xmax=500, xtick={1,10,100,500},
  xticklabels={1$\times$,10$\times$,100$\times$,500$\times$},
  xlabel={Unique environment states ($\times$ the solution's)},
]
  \flintEvalStatesLegend
  \flintEvalPeoplePlots{\flintStates}{multiple}
  \flintEvalPlots{\flintStates}{multiple}
\end{axis}
\end{tikzpicture}
\vspace{-0.6em}
\caption{\textbf{Solve rate against unique environment states visited.}
The horizontal axis normalizes each run's distinct physical states by those visited in the builder's recorded solution of the same environment variant.
A run counts as solved at a multiple only if it succeeds within that state count; unsuccessful runs remain in the denominator.
We average over evaluated variants within each environment, then over environments.
The curves describe recorded episodes, with all 283 environments for models and 282 for human playtesters; the reference solutions are not necessarily minimal.}
\label{fig:states}
\end{figure}

\Fig{states} measures exploration by the number of distinct physical states visited, normalized by the builder's recorded solution for the same environment variant.
A state records the poses of bodies, the held piece, and the water and fire state. The player's position is excluded, and revisiting a state does not increase the count.
The reference is a verified solution, not necessarily the shortest one.
At $10\times$ the reference state count, \geminineon, \geminiargon, \gptastra, and \opusfivefive solve $93.9\%$, $91.0\%$, $85.6\%$, and $74.4\%$ of environments, respectively, compared with $65.6\%$ for humans.
These curves describe the recorded trajectories rather than new evaluations with a state limit.
Unlike SCE, they use a recorded solution as the reference and measure states rather than human cost; fewer states need not imply lower monetary cost.

\subsection{Composition of Low-SCE Runs}
\label{app:low-sce-composition}
We examine which abilities and mechanism families occur most often among each model's least efficient successful episodes.
We retain episodes solved within \$500 with a successful human reference for the same environment variant, using the cheapest human play when several are available.
The bottom SCE quartile contains 127 of 508 episodes for \geminineon, 119 of 478 for \gptastra, 111 of 446 for \opusfivefive, and 125 of 503 for \geminiargon, rounding down and excluding failures.

\begin{figure}[!htbp]
\centering
\resizebox{\linewidth}{!}{\input{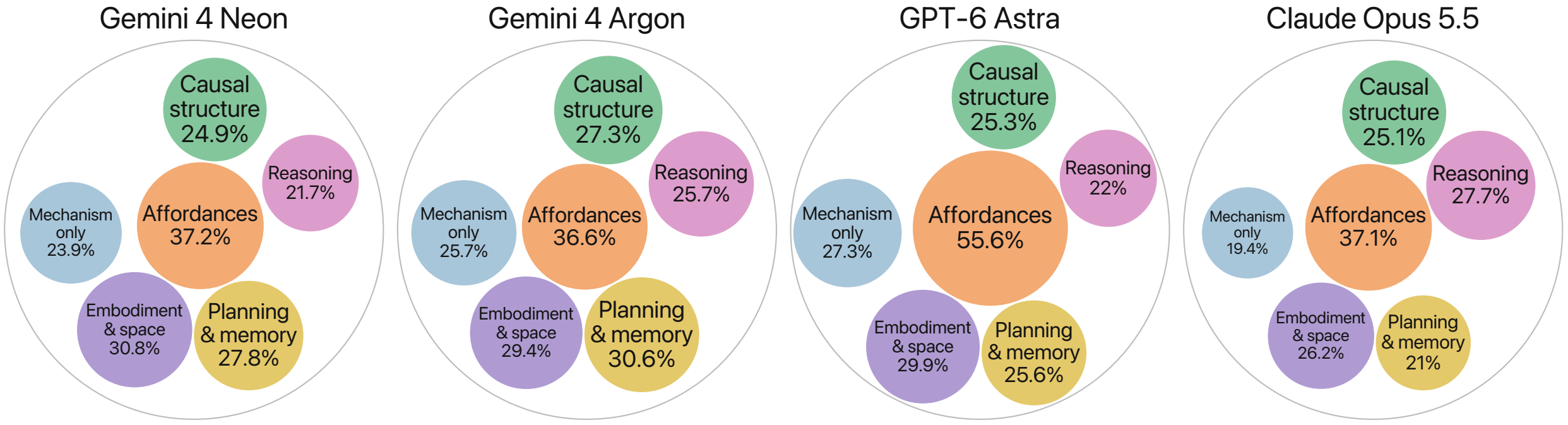}}
\par\setlength{\abovecaptionskip}{5pt}
\caption{\textbf{Ability groups of relatively inefficient solutions.}
Bubble area and labels give the fraction of each group's matched successful episodes in the model's bottom SCE quartile.
Successes are within \$500; SCE uses the cheapest successful human play on the same environment variant at \$25/h.
Groups may overlap. Colors identify groups, and area scales are shared across models.}
\label{fig:sce_groups_relative}
\end{figure}

\begin{figure}[!htbp]
\centering
\resizebox{\linewidth}{!}{\input{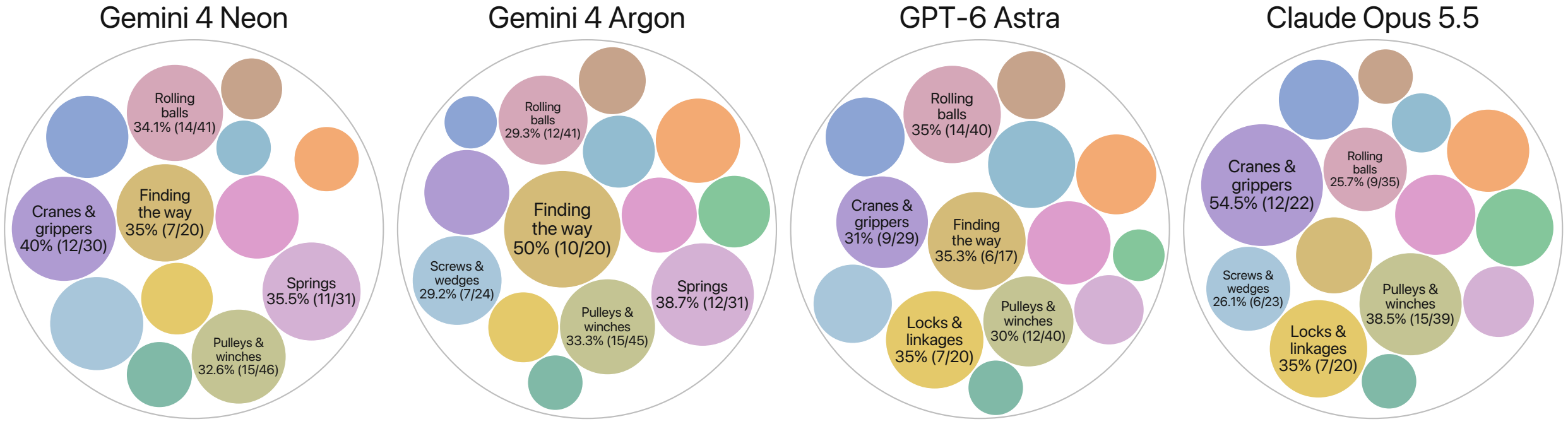}}
\par\setlength{\abovecaptionskip}{5pt}
\caption{\textbf{Mechanism families of relatively inefficient solutions.}
The same successful episodes and SCE quartiles as in \Fig{sce_groups_relative}, grouped by family.
Only the 14 families with at least ten benchmark environments are shown; the filter does not change quartile membership.
Bubble area shows each family's bottom-quartile fraction. The five largest fractions are labeled with percentages and episode counts.
Colors and area scales are shared across models.}
\label{fig:sce_families_relative}
\end{figure}

In \Fig{sce_groups_relative} and \Fig{sce_families_relative}, bubble area shows the fraction of a category's matched successful episodes in this quartile.
A fraction above $25\%$ indicates concentration among the least efficient successes.
Area scales are shared across models within each figure.

\textbf{Ability groups.}
\Fig{sce_groups_relative} uses the six groups in \Fig{quant}; an environment may belong to more than one group.
Affordance tasks have the largest bottom-quartile fraction for all four models: $37.2\%$ for \geminineon, $55.6\%$ for \gptastra, $37.1\%$ for \opusfivefive, and $36.6\%$ for \geminiargon.
Most other groups are closer to $25\%$, suggesting that inefficient solutions occur across a broad range of abilities.

\textbf{Mechanism families.}
\Fig{sce_families_relative} shows the 14 of 23 families containing at least ten distinct benchmark environments.
This size filter reduces the influence of very small families; quartile membership is computed before filtering and remains unchanged.
The largest concentrations differ across models: cranes and grippers for \geminineon ($12/30$, $40.0\%$) and \opusfivefive ($12/22$, $54.5\%$), and finding the way for \geminiargon ($10/20$, $50.0\%$).
\gptastra has a flatter profile, with finding the way, locks and linkages, and rolling balls each near $35\%$.
These are descriptive differences among matched successes, with multiple variants of an environment counted as separate episodes; they do not establish statistically significant differences between families.

\FloatBarrier
\section{Evaluation Harness}
\label{app:harness}
Every model plays through the same harness, which gives it the controls a human player has and nothing else.
The model's only tool is \texttt{act}, which plays one action; it has no shell, files, scratchpad, or network access.
In one model call, the model may use \texttt{act} several times.
The actions are played in order, and the next call returns the result of each: the frames it produced and a short status line.
The status line gives the number of actions used so far and, when a person's screen would show one, the same caption, such as ``Nothing to click there'', ``Too far to reach'', or ``It goes no further that way. Right-click to bring it back''.
For \gptastra, \geminiargon, and \opusfivefive, captions accompany $5$--$9\%$ of actions.
All models receive the same system prompt, the same opening, and the same limits.

\textbf{System prompt and opening.}
The system prompt lists the controls. We reproduce it verbatim below, including the original wording of the environment descriptions.
The opening message, sent with the first view, reads ``This game does not tell you its goal: work out from the room itself what it wants.''
The 3 environments whose goal can only be put into words state it instead, \eg ``Goal of this game: Set the crates on the rack, heaviest at the red end.''
In the 25 environments where the player has a robot body, the opening first says ``Your robot is solid in this room: it weighs 60 kg, stands on things and blocks beams'', and the reset line of the system prompt says that a reset also takes the player back to where it started; in two of these environments, the click note also gives the robot's reach.

\textbf{Context.}
Once a conversation passes 100k input tokens, old frames are cleared, keeping the last ten action results.
The GPT models are run through OpenAI's Codex client, which instead starts a fresh thread from the observable history at the same threshold.

\textbf{Backends and reasoning settings.}
The Claude models are run through Anthropic's API with adaptive thinking at effort high, and \geminiargon through Google's API at thinking level high.
\gptastra and \gptsol are run through the Codex client at effort high.
\kimi, \kimithreeonepro, and \qwen are served on our own servers, at reasoning effort high for the Kimi models and xhigh for \qwen.

\begin{table}[p]
\noindent\textbf{Evaluation system prompt (verbatim).}
\begingroup
\renewcommand{\small}{\fontsize{9}{10}\selectfont}
\setlength{\parskip}{3pt}
\renewenvironment{quote}{\list{}{\leftmargin=8pt\rightmargin=8pt\topsep=3pt}\item\relax}{\endlist}
\begin{quote}
\small
You are in an unfamiliar interactive 3D room. Discover how it works and make the room reach its visually indicated solved state. Use only the provided controls.

Play by calling the act tool; each call plays one action. You may call it several times in one reply: the actions are played in order, and you are shown what each one did.

Actions:
\begin{itemize}[nosep,leftmargin=1.2em]
\item forward, back, left, right: move 0.6m in that direction (egocentric; left/right strafe); with a number, that many steps as one action, up to 20 (e.g. forward 5)
\item turn\_left \textless{}deg\textgreater{}, turn\_right \textless{}deg\textgreater{}, turn\_up \textless{}deg\textgreater{}, turn\_down \textless{}deg\textgreater{}: rotate the camera by the given degrees
\item left\_click: take the piece under the center crosshair, or push the part under it at the spot the crosshair is on: a part moves as a push there would move it (a spot that moves toward or away from you goes away from you; a part moving across your view goes the way a push from that side of it sends it, toward its middle; failing both, into the face pushed; a part turning about your line of sight, such as a wheel seen face on, turns clockwise as you see it)
\item right\_click: put the piece you are carrying down where the crosshair is, or pull the part under it at that spot: always the other way from a left click on the same spot
\item drag\_up, drag\_down, drag\_left, drag\_right: drag the part under the crosshair one stop that way across your view, as a hand would: a part sliding across your view goes the way it is dragged, and a part that turns turns as its top is dragged (turning about an upright axis, as its side nearest you is), so the same drag works a part the same way wherever you take hold of it and wherever its handle stands. A part that moves no way near that way goes nowhere. Each costs one action, like a click
\item push, pull: nudge the piece under the crosshair 2cm across the ground, away from you or toward you, without picking it up. It stops if it meets something. Only a piece you could pick up can be nudged. Each costs one action, like a click
\item push, pull while you carry a tool (a pole or a hook): push thrusts it from your hand toward the crosshair and draws it back; pull reaches it out the same way, dips its end and draws it back toward you. It moves things only by touching them: it stops at what it cannot shift, and a hook drags what it catches. A tool you carry shows in your hand, pointing where it would go, with no pale copy. Each costs one action
\item turn\_piece\_left, turn\_piece\_right: turn the piece you are carrying 15 degrees about the vertical
\item tilt\_piece\_forward, tilt\_piece\_back: tilt the piece you are carrying 15 degrees forward (its top away from you) or back (toward you)
\item roll\_piece\_left, roll\_piece\_right: roll the piece you are carrying 15 degrees about your line of sight, its top to your left or right
\item reset: put everything in the room back where it started. It costs one action, like a click; actions already used are not returned, and you stay where you are
\item undo: take back your last click, drag, push or pull that did something, with whatever came after it: the room goes back to just as it was before it. Again takes back the one before, back to the last reset. It costs one action, like a reset; actions already used are not returned
\item wait: let the room run on without doing anything
\end{itemize}

While you carry a piece, a pale copy of it shows where it would land, red where it cannot go. The piece itself is not drawn, and no copy shows while the crosshair finds nowhere to put it; you carry it until you put it down.

Prefix any movement, click, drag, push, pull, piece turn, tilt or roll with ``s'' for a shift (coarse) variant (e.g. sforward, sforward 5, sleft\_click, sdrag\_right, spush). Shift is not available for camera turns, reset, undo or wait. Shift multiplies movement distance by 1.8, click and drag step and nudge distance by 5, a tool's stroke by 2, and piece turns, tilts and rolls by 6.

Notes:
\begin{itemize}[nosep,leftmargin=1.2em]
\item Generally, you should try to reach the solved state as fast as you can. Specifically, you need to be efficient in your interactions and navigations.
\item Never use a turn value of 0. It does nothing.
\item The crosshair is the exact center of each frame (1024 by 640 pixels). The frame's left and right edges are 44 degrees from it, its top and bottom 31. Turns turn your view about your eye, up or down at most 69 degrees.
\item A click acts on what is under the crosshair, up to 8 m away. If nothing is, it acts on a part in plain view within about 3 degrees of the crosshair and 4.5 m. A part a click would work lights white while the crosshair is on it; a piece you could take never lights.
\item Infer whether an action worked from the rendered frame and transition frames. When a person's screen would say why the game refused an action, or what it has to tell about the room, the results give its words; otherwise no message is returned. Not every refusal says why. Actions used counts every click, drag, push and pull, whether or not it reaches anything, every turn, tilt or roll of a piece you carry, and resets and undos.
\item The game ends by itself as soon as the room reaches its solved state. While you are still shown frames, it has not. A reply that calls no act is told the room is not solved; a second such reply in a row ends your play.
\end{itemize}
\end{quote}

\endgroup
\end{table}
\section{Interaction Measures}
\label{app:interaction}
This appendix defines the measures behind \Fig{discovery} and reports further views of them.

\textbf{Model calls.}
As described in \Sec{protocol}, the agent plays in a loop of model calls: each call sends the model the feedback on its latest actions, and the model responds with one or more new actions.
We count these calls rather than the actions for two reasons.
First, models differ in how many actions they send in one call: \gptastra and \gptsol send exactly one, \geminiargon $3.2$ on average, and the other models $1.1$--$2.6$.
Second, each model chooses how finely to split a movement: one tenth of \geminiargon's view turns are $2^\circ$ or less, and another tenth $56^\circ$ or more.
Action counts therefore depend on how finely a model divides its movements. Model calls measure the number of observation--action cycles instead.

\textbf{New environment states.}
An environment state records the poses of the bodies, the piece the player holds, and the water and fire, as in \Appendix{unique-states}; the player's own position is not part of it.
An action other than walking, undo, or reset brings the environment to a new state when it leaves the environment in a state it has not been in before during the episode.
We obtain the states by replaying every recorded episode in the simulator.
The measures based on these states leave out the 22 environment variants whose recorded solution operates no part: walking alone solves them, and walking never counts as bringing a new state.

\begin{figure}[!htbp]
    \centering
    \includegraphics[width=\linewidth]{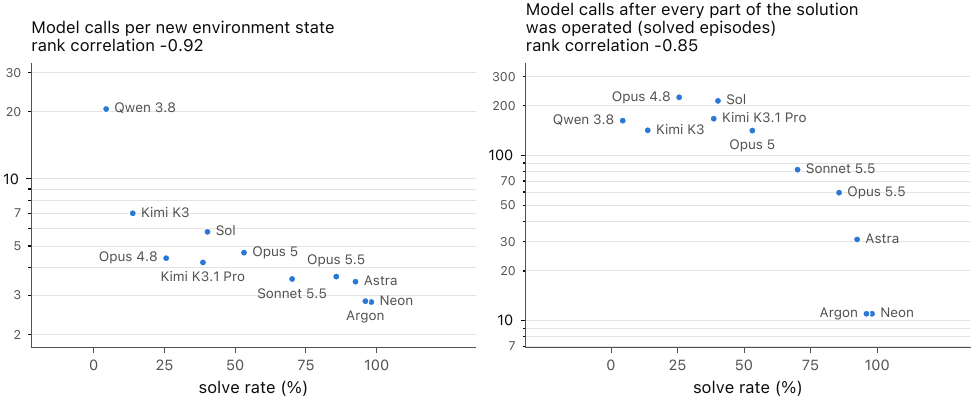}
    \vspace{-0.6em}
    \caption{\textbf{Interaction measures against solve rate.}
    Each dot is one model.
    \emph{Left:} model calls per new environment state, the median over the model's episodes.
    \emph{Right:} model calls after the agent has operated every part of the solution, the median over the model's solved episodes.
    Both vertical axes are logarithmic.}
    \label{fig:measures}
\end{figure}

\textbf{Model calls per new environment state.}
For each episode, we divide the number of model calls by the number of new environment states plus one, for the state the episode starts in.
The median number of model calls per new environment state ranges from $2.8$ (\geminineon and \geminiargon) to $20.6$ (\qwen).
Across the eleven models, the fewer model calls an agent needs per new environment state, the higher its solve rate (Spearman's $\rho=-0.92$; \Fig{measures}, left).
The same holds for the model calls it needs after operating every part of the solution ($\rho=-0.85$; \Fig{measures}, right).

\begin{figure}[!htbp]
    \centering
    \includegraphics[width=.8\linewidth]{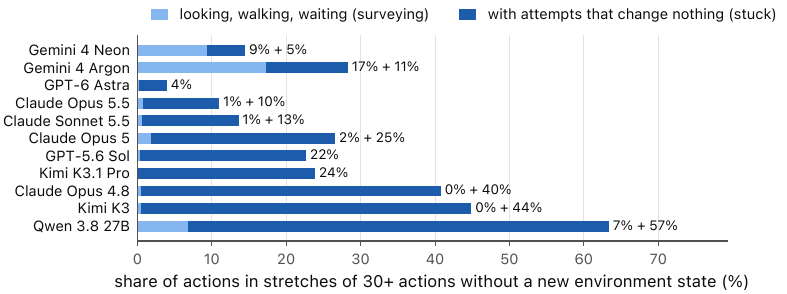}
    \vspace{-0.6em}
    \caption{\textbf{Long stretches without a new environment state.}
    The share of an episode's actions that fall in stretches of 30 or more actions without a new environment state, averaged over each model's episodes.
    The light part of each bar shows stretches spent only looking around, walking, or waiting (surveying), and the dark part stretches with manipulation attempts that change nothing (stuck).}
    \label{fig:long_periods}
\end{figure}

\textbf{Long stretches without a new environment state.}
\Fig{long_periods} splits the stretches of 30 or more actions without a new environment state into two kinds.
A model's share is the mean, over its episodes, of the share of each episode's actions in such stretches.
Stretches spent only looking around, walking, or waiting (surveying) take at most $1.8\%$ of the actions of every model except \geminiargon ($17.3\%$), \geminineon ($9.3\%$), and \qwen ($6.8\%$, mostly waiting).
Stretches that contain manipulation attempts but change nothing (stuck) take $4$--$13\%$ of the actions of the five strongest models and $22$--$57\%$ of those of the other six.
Models that are stuck for a larger share of their actions solve fewer environments ($\rho=-0.93$); the share spent surveying shows no such relation ($\rho=0.35$).

\textbf{Finding the parts vs.\ using them: further views.}
The parts of a solution are the handles and bodies that the recorded solution of that environment variant operates; the split falls at the model call in which the agent operates the last of them for the first time.
The 22 environment variants whose recorded solution operates no part have no split and are left out.
\Fig{discovery_own} shows each model on its own solved episodes: finding the parts takes a median of $25$--$64$ model calls, and what follows takes from 11 (\geminineon and \geminiargon) to 225 (\opusfoureight).
The successful episodes differ between models. Weaker models solve a smaller subset (\qwen contributes 34 episodes), so these medians cannot isolate differences between models on the same tasks. \Fig{discovery} uses matched environment variants for that comparison.

\newcommand{\flintDiscoveryOwn}{%
\begin{figure}[!htbp]
    \centering
    \includegraphics[width=.8\linewidth]{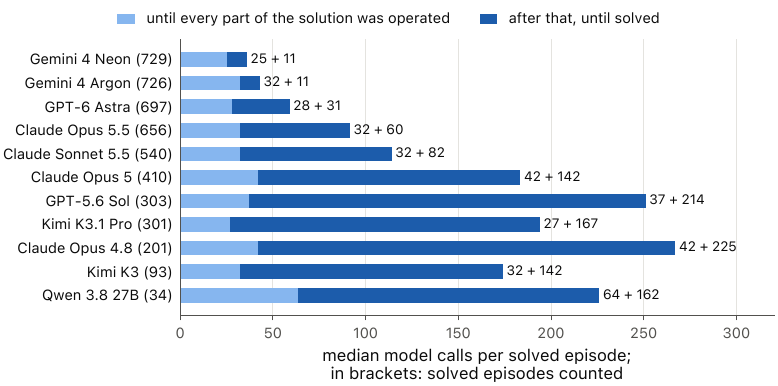}
    \vspace{-0.6em}
    \caption{\textbf{Finding the parts vs.\ using them, on each model's own solved episodes.}
    The light part of each bar shows the median number of model calls until the agent had operated every part of the solution, and the dark part the median after that, until the environment was solved.
    The number in brackets counts the solved episodes in which the model operated every part.}
    \label{fig:discovery_own}\end{figure}}

\newcommand{\flintDiscoveryFailed}{%
\begin{figure}[!htbp]
    \centering
    \includegraphics[width=\linewidth]{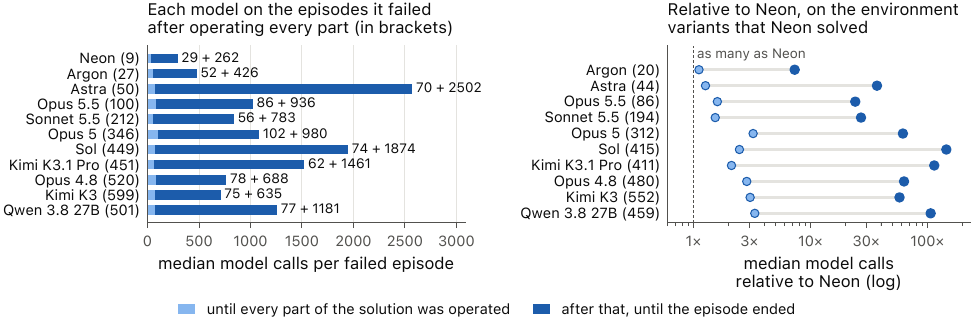}
    \vspace{-1.2em}
    \caption{\textbf{Finding the parts vs.\ using them, on failed episodes.}
    \emph{Left:} each model's failed episodes in which it had operated every part of the solution (number in brackets).
    The light part of each bar shows the median number of model calls until the model had operated every part, and the dark part the median after that, until the episode ended.
    \emph{Right:} every other model against \geminineon, on the environment variants that the model failed and \geminineon solved, both after operating every part (number in brackets).
    Each dot shows how many times as many model calls the model needed as \geminineon, before every part was operated (light) and after (dark), on a log scale.
    After that point, the model's count runs until its episode ends, and \geminineon's until it solves the environment.}
    \label{fig:discovery_failed}\end{figure}}

\newcommand{\flintDiscoveryAll}{%
\begin{figure}[!htbp]
    \centering
    \includegraphics[width=.8\linewidth]{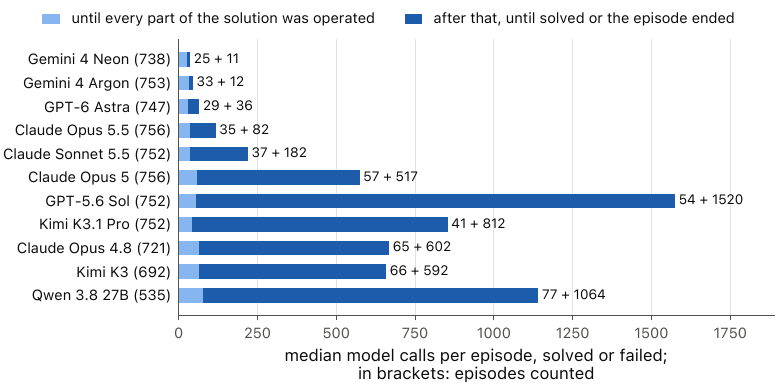}
    \vspace{-0.6em}
    \caption{\textbf{Finding the parts vs.\ using them, on every episode, solved or failed.}
    The light part of each bar shows the median number of model calls until every part of the solution was operated, and the dark part the median after that, until the environment was solved or the episode ended.
    The number in brackets counts the episodes in which the model operated every part.}
    \label{fig:discovery_all}\end{figure}}

\newcommand{\flintDiscoveryActions}{%
\begin{figure}[!htbp]
    \centering
    \includegraphics[width=.7\linewidth]{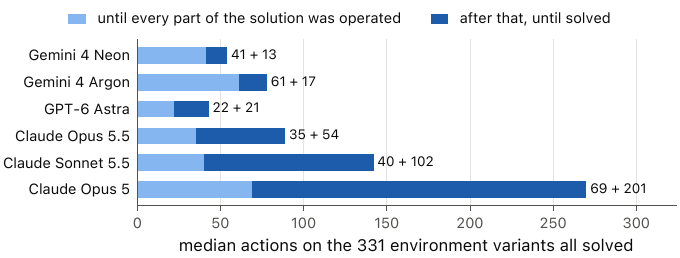}
    \vspace{-0.6em}
    \caption{\textbf{Finding the parts vs.\ using them, counted in actions.}
    The left panel of \Fig{discovery}, on the same 331 environment variants, with actions counted instead of model calls.
    The light part of each bar shows the median number of actions until every part of the solution was operated, and the dark part the median after that, until the environment was solved.}
    \label{fig:discovery_actions}\end{figure}}

\flintDiscoveryOwn

\begin{figure}[!htbp]
    \centering
    \sidecaption{%
        \caption{\textbf{Failures after operating every part of the solution.}
        Share of each model's failed episodes in which it had already operated every part that the environment variant's recorded solution uses.
        Each bar is labeled with the number of these episodes and the model's number of failed episodes outside the 22 environment variants whose recorded solution operates no part.}
        \label{fig:failed_after}}{%
        \includegraphics[width=.55\linewidth]{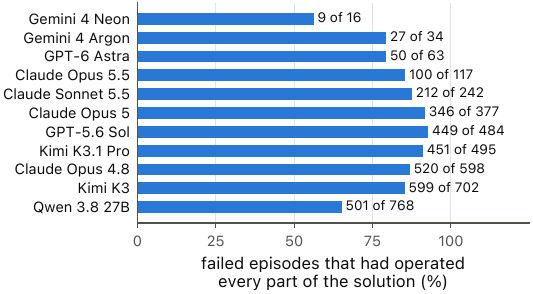}}
\end{figure}

\Fig{failed_after} shows, for each model, the share of its failed episodes in which it had already operated every part: $56$--$93\%$.

\Fig{discovery_failed} shows the failed episodes in which the agent had operated every part.
On the environment variants that a model failed in this way and \geminineon solved, the model took a median of $45$--$100$ model calls to operate every part, against \geminineon's $21$--$50$.
It then spent another $410$--$2{,}600$ calls without solving the environment, where \geminineon needed $11$--$69$ to finish.

\flintDiscoveryFailed

\Fig{discovery_all} pools every episode in which the agent operated every part, solved or failed: finding the parts takes $25$--$77$ model calls for every model, and what follows takes from 11 (\geminineon) to over 1{,}500 (\gptsol).
These long counts come mostly from failed episodes, which run until the agent gives up or reaches a limit.

\flintDiscoveryAll

\Fig{discovery_actions} repeats the left panel of \Fig{discovery} in actions instead of model calls.

\flintDiscoveryActions
\FloatBarrier
\section{Controls Tutorial}
\label{app:tutorial}
We test control execution in 12 simple tutorial environments, each teaching one control (\Tab{tutorial}).
Each states what to move and where, but not which button or key to use. The last instead hides its goal, as the benchmark environments do.

\begin{table}[!htbp]
\centering
\caption{\textbf{The controls tutorial.}
Actions each model took to solve each tutorial environment, against the recorded solution's.
$^{*}$: solved, but not at a first try (after a reset or an undo); \xmark: not solved; ---: not played.
Limits per environment: 15 minutes, \$20, and ten times the solution's actions.}
\label{tbl:tutorial}
\small
\setlength{\tabcolsep}{4pt}
\resizebox{\linewidth}{!}{\begin{tabular}{llrrrrr}
\toprule
Environment & Control taught & Solution & \geminiargon & \opusfivefive & Haiku 5.5 high & Haiku 5.5 low \\
\midrule
Lever row & click a part, and click it back & 3 & 4 & 3 & 9 & 12 \\
Sliding block & drag a part along its rail & 3 & 5 & 5 & 7 & 9 \\
Flag winch & wind a part with Shift-click & 25 & 5 & 5 & 26 & 33 \\
Crate and table & take a piece and put it down & 2 & 2 & 2 & 2 & 5 \\
Plank and trestles & turn a carried piece & 2 & 3 & 2 & 5 & 15 \\
Gear and axle & tilt a carried piece to fit & 2 & 3 & 2 & 5 & \xmark \\
Pole and ball & push with a tool; undo and reset & 2 & 4 & 2 & 17$^{*}$ & 15$^{*}$ \\
Hook and bucket & pull with a tool & 2 & 4 & 4 & 7 & \xmark \\
Hook and rack & put a tool down & 2 & 3 & --- & 4 & 10 \\
Plank and flag & the robot's weight & 0 & 0 & 0 & 8 & 0 \\
Crate and latch & the robot's reach; stepping up & 3 & 3 & 3 & 7 & \xmark \\
Lamp and crate & goal hidden: read it from the environment & 4 & 6 & --- & 6 & 28 \\
\midrule
\multicolumn{3}{l}{Solved (at a first try)} & 12 (12) & 10 (10) & 12 (11) & 9 (8) \\
\bottomrule
\end{tabular}}
\end{table}

These runs use a limit of 15 minutes, \$20, and ten times the solution's actions per environment.
\geminiargon solves all 12 environments, each at a first try (with no reset or undo), in at most 6 actions per environment, for $\$2.48$ in total.
\opusfivefive solves all 10 of the environments it played, each at a first try.
Claude Haiku 5.5 solves all 12 at high reasoning effort (11 at a first try), and 9 at low effort.
These results suggest that basic control execution is not the main obstacle for the frontier models tested here.

\section{Memory Across Attempts}
\label{app:memento}
We test whether what an agent learns in one play of an environment carries over to another variant of it.
\opusfivefive plays three variants of each of 218 environments in a row, each play in a fresh conversation that keeps nothing of the one before but a note the model wrote itself at its end.
We compare no note with notes of at most 50 or 200 characters, using the same variant order in every condition.
The variants share a mechanism but require different solutions, testing whether the agent can carry mechanism knowledge across instances.
Each play has a limit of 15 minutes and \$20.

\Tab{memento} shows the results.

\begin{table}[!htbp]
\centering
\caption{\textbf{Memory across attempts.}
Solve rate of \opusfivefive on three variants of each of 218 environments played in a row, by the length of the note it may carry from one play to the next.
The last two columns split the later plays by whether the first play was solved; in brackets, the number of environments.}
\label{tbl:memento}
\small
\setlength{\tabcolsep}{5pt}
\begin{tabular}{lrrrr}
\toprule
Note allowed & Play 1 & Plays 2--3 & \shortstack{Plays 2--3 after\\a solved play 1} & \shortstack{Plays 2--3 after\\a failed play 1} \\
\midrule
None & $42.2\%$ & $37.2\%$ & $64\%$ (92) & $17\%$ (126) \\
50 characters & $35.8\%$ & $44.8\%$ & $78\%$ (78) & $26\%$ (140) \\
200 characters & $38.5\%$ & $49.8\%$ & $79\%$ (84) & $31\%$ (134) \\
\bottomrule
\end{tabular}
\end{table}

Before any note is available, first-play solve rates range from $35.8\%$ to $42.2\%$.
On the second and third plays, a note of 200 characters raises the solve rate from $37.2\%$ to $49.8\%$ ($+12.6$ points; $95\%$ interval $+7.6$ to $+17.7$ from 4{,}000 resamples of the environments), and a note of 50 characters to $44.8\%$.
The note helps both after a solved first play ($79\%$ against $64\%$) and after a failed one ($31\%$ against $17\%$), so the agent carries over what it learned even from a failure.

\section{Reruns and Mechanism Descriptions}
\label{app:reruns}
Two control experiments separate the effect of telling an agent how an environment works from the effect of simply letting it try again.

\textbf{Plain reruns.}
\gptastra and \gptsol play variant 0 of every environment a second time, from scratch, with the same prompt and the same \$20 limit.
We compare each environment with its play in the main evaluation, counted as solved only within \$20.
The second play solves 8 of the 45 environments that \gptastra failed in the evaluation ($18\%$) and 25 of the 198 that \gptsol failed ($13\%$).
It also fails about as many environments that the evaluation solved (10 and 28), leaving similar solve rates: $84.1\%$ and $83.4\%$ for \gptastra, $30.0\%$ and $29.0\%$ for \gptsol.

\textbf{Mechanism descriptions.}
Each environment has short mechanism notes that say how its parts behave, such as ``The beam swings on its post. The weights on the table are carried and set down on a pan; bigger ones are heavier.''
The notes come before the opening line and are the same for every variant of an environment.
They describe how the parts behave, never the goal or which actions to take.
\gptastra and \gptsol play variants 0 and 1 of every environment again with these notes added to the prompt, under a limit of \$20 and otherwise the same protocol.
\Tab{reruns} compares each variant with the same variant in the main evaluation, counted as solved only within \$20.

\begin{table}[!htbp]
\centering
\caption{\textbf{Mechanism descriptions on every environment.}
Solve rate at a \$20 limit of variants 0 and 1 of every environment, without and with the environment's mechanism notes in the prompt, averaged over variants within each environment and then over environments.
``Only with'' and ``only without'' count the variants solved in one condition but not the other; the median cost is over variants solved in both.}
\label{tbl:reruns}
\small
\setlength{\tabcolsep}{4pt}
\resizebox{\linewidth}{!}{\begin{tabular}{lrrrrrrr}
\toprule
& & \multicolumn{2}{c}{Solved at \$20} & & & & Median cost \\
\cmidrule(lr){3-4}
Agent & Variants & Without & With & Difference (95\% interval) & Only with & Only without & without / with \\
\midrule
\gptastra & 552 & $85.9\%$ & $92.8\%$ & $+6.9$ ($+3.7$ to $+10.2$) & 53 & 14 & \$2.38 / \$1.37 \\
\gptsol & 552 & $29.9\%$ & $49.6\%$ & $+19.8$ ($+15.2$ to $+24.4$) & 138 & 29 & \$4.34 / \$1.73 \\
\bottomrule
\end{tabular}}
\end{table}

The notes raise \gptastra's solve rate from $85.9\%$ to $92.8\%$ and \gptsol's from $29.9\%$ to $49.6\%$, above \gptsol's own solve rate at \$500 without them on the same variants ($41.9\%$).
The paired comparison includes both improvements and regressions: the notes solve 53 variants that \gptastra failed without them and lose 14, and 138 and 29 for \gptsol (exact McNemar test, $p<10^{-5}$ for both).
On the variants solved both ways, the notes also cut the median cost of a solve, from \$2.38 to \$1.37 for \gptastra and from \$4.34 to \$1.73 for \gptsol.
On variant 0, the notes solve 30 of the 45 environments that \gptastra failed in the evaluation and 74 of \gptsol's 198, against 8 and 25 for a plain rerun.
Mechanism descriptions therefore improve solve rate beyond the gains from a second attempt alone, with larger gains for the weaker model.

\clearpage
\section{Environment Catalogue}
\label{app:rooms}
\label{app:categories}
\label{app:generators}

This catalogue shows all 283 environments in \benchname, each as the agent first sees its first variant.
Each environment is a puzzle built from simple machines. Of the 283 environments, 267 have three or more variants that share a mechanism but require different solutions.
The environments are grouped into 23 families, the largest first.
Families are assigned by hand during design and identify the principal mechanism, such as pulleys and winches, springs, or water, or the task type, such as finding the way or planning in tight spaces.

\noindent\makebox[\linewidth][c]{\includegraphics[width=396pt]{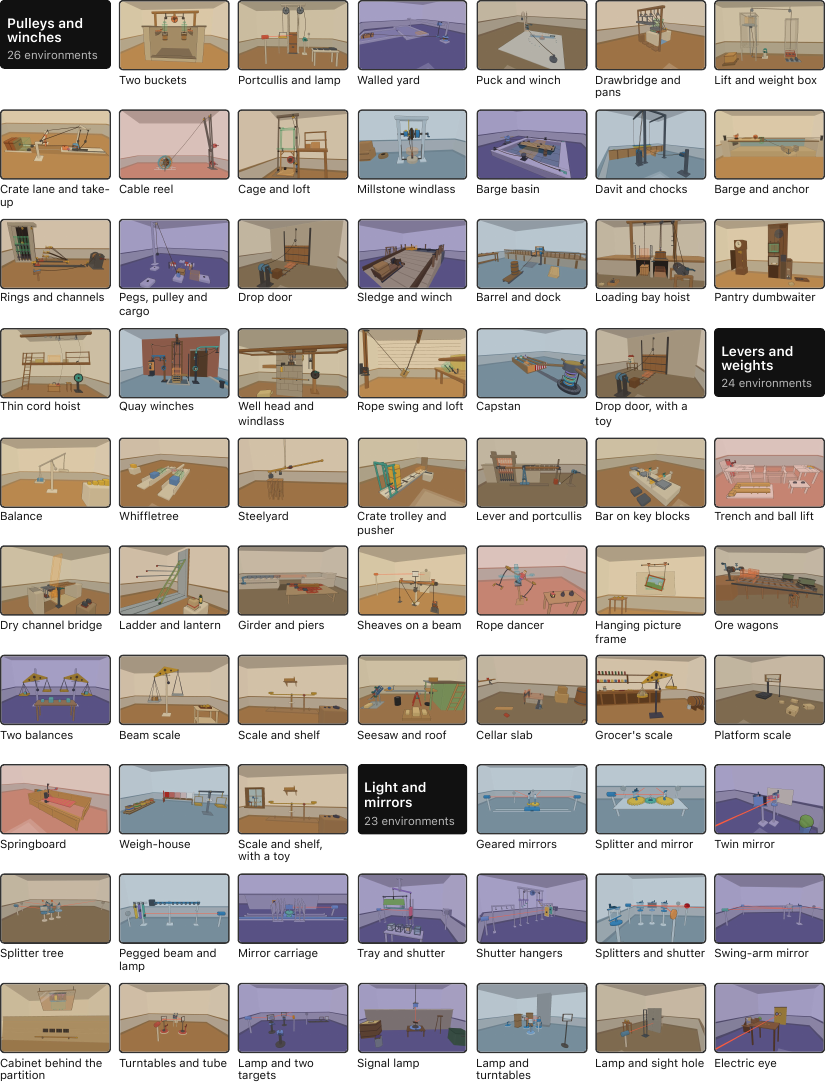}}\par

\clearpage
\noindent\makebox[\linewidth][c]{\includegraphics[width=396pt]{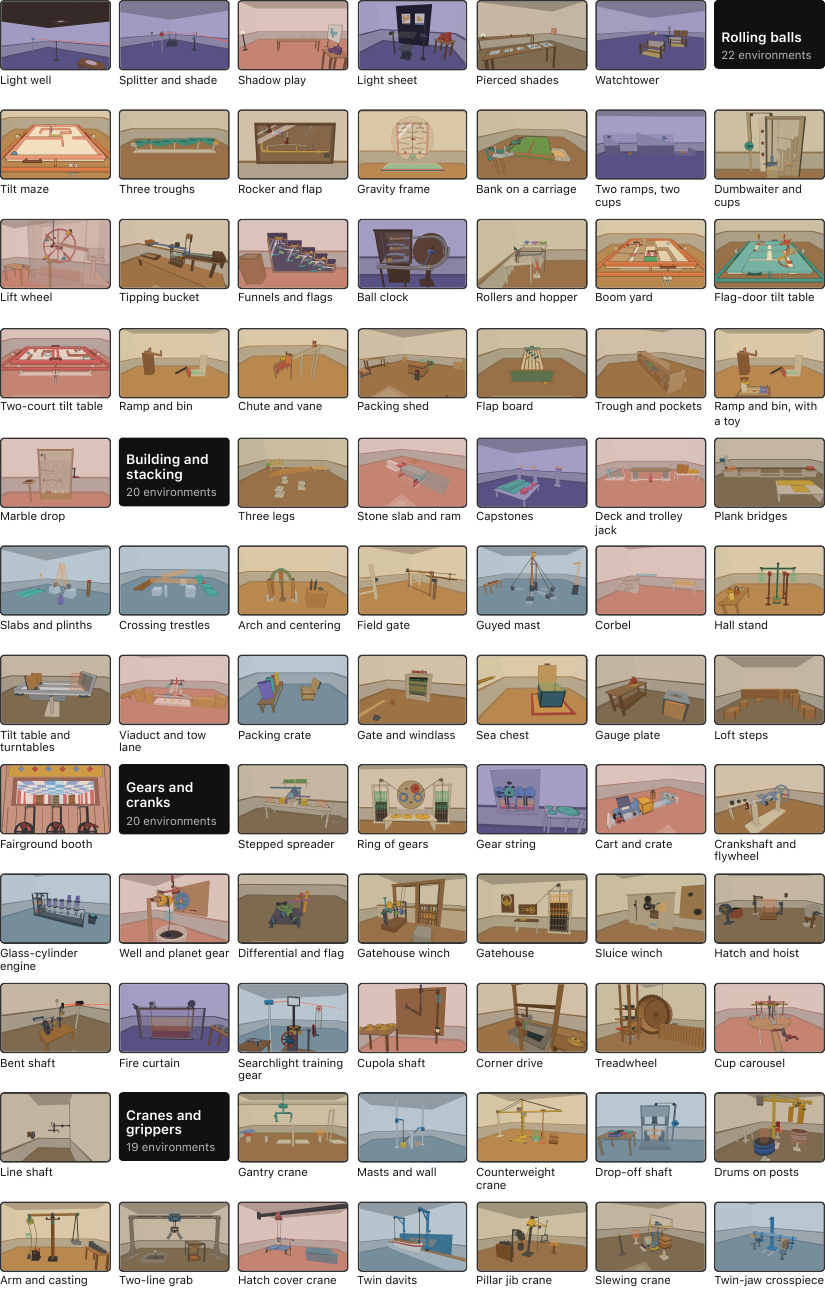}}\par

\clearpage
\noindent\makebox[\linewidth][c]{\includegraphics[width=396pt]{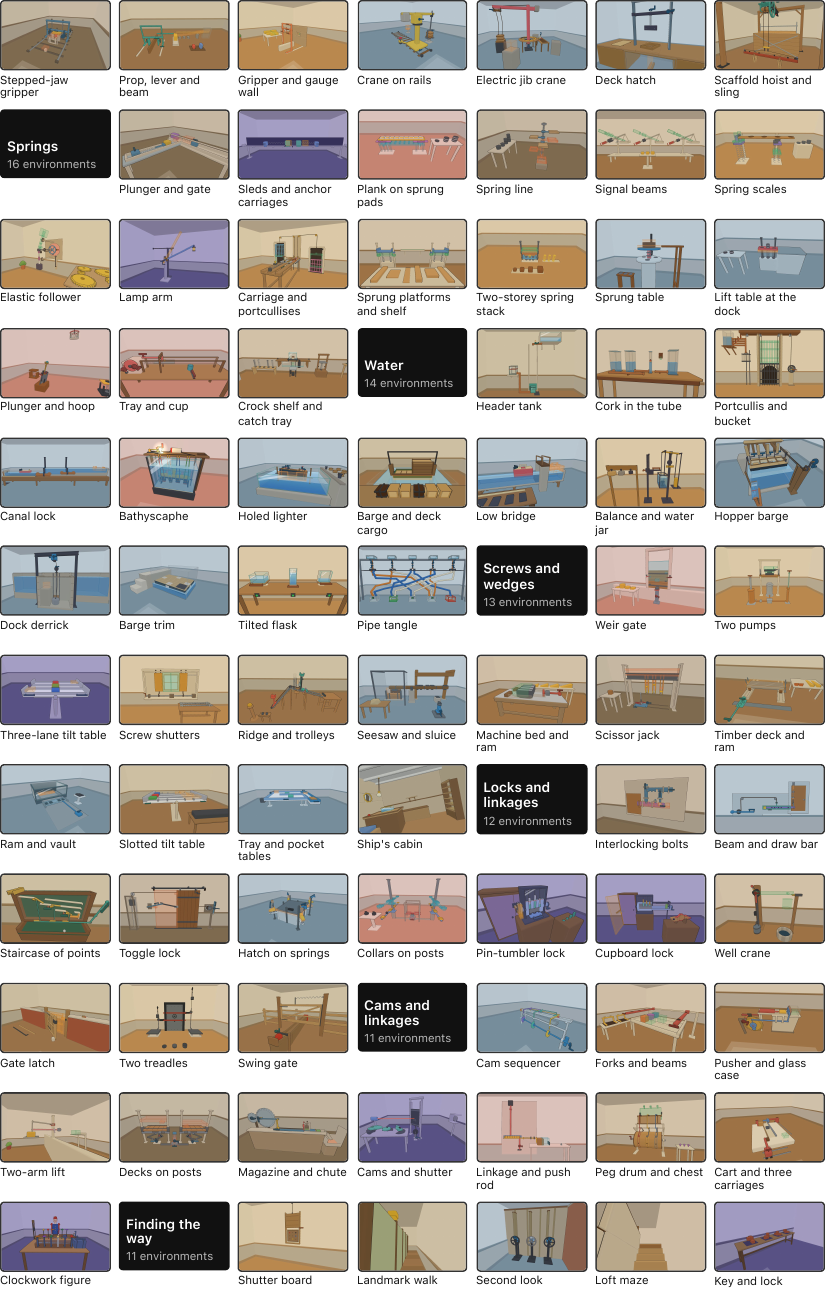}}\par

\clearpage
\noindent\makebox[\linewidth][c]{\includegraphics[width=396pt]{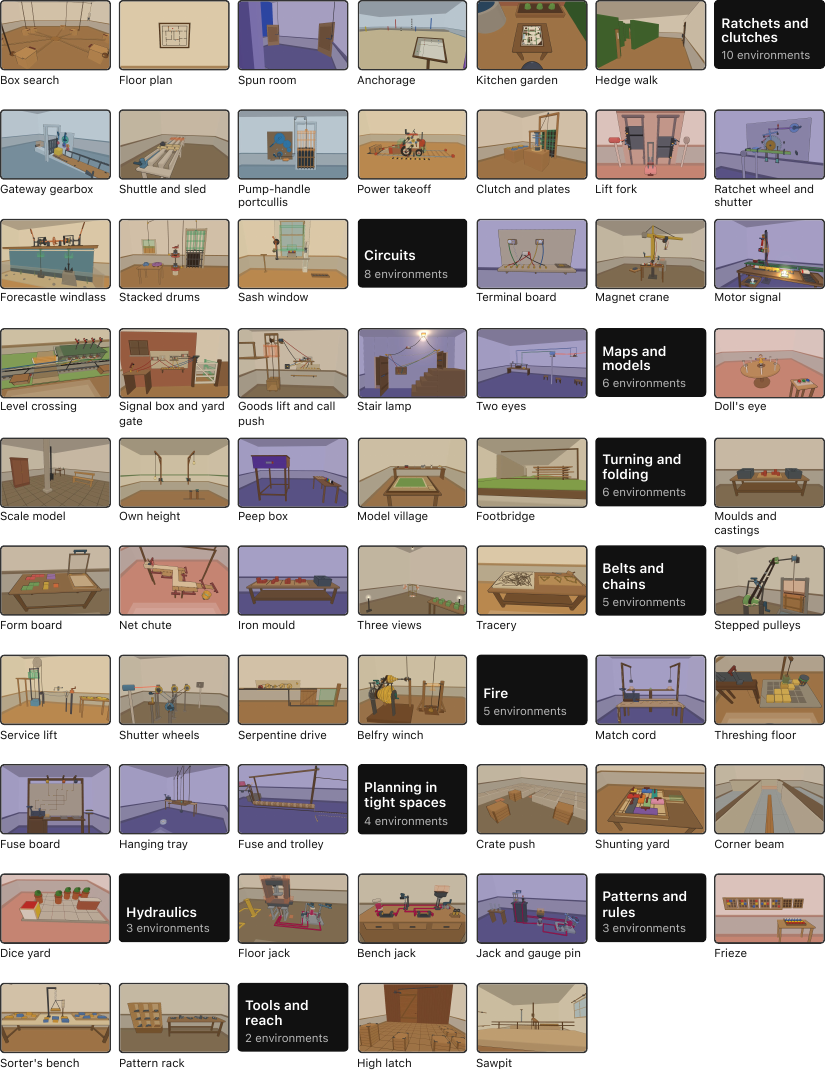}}\par

\end{document}